\documentclass{article}

\usepackage{arxiv}

\usepackage[utf8]{inputenc}
\usepackage[T1]{fontenc}
\usepackage{hyperref}
\usepackage{url}
\usepackage{booktabs}
\usepackage{amsmath}
\usepackage{amsfonts}
\usepackage{amssymb}
\usepackage{nicefrac}
\usepackage{microtype}
\usepackage{graphicx}
\usepackage{natbib}
\usepackage{doi}
\usepackage{array}
\usepackage{tabularx}
\usepackage{longtable}
\usepackage{float}
\usepackage{xspace}
\usepackage{multirow}
\usepackage{xcolor}
\usepackage{caption}
\usepackage{subcaption}
\usepackage{pifont}
\usepackage{enumitem}
\usepackage{tikz}
\usepackage[capitalise,noabbrev]{cleveref}

\newcommand{\DR}{\mbox{DRAFT-R}\xspace}

\newcommand{\up}{$\uparrow$}
\newcommand{\down}{$\downarrow$}
\newcommand{\ok}{\ding{51}}
\newcommand{\partok}{$\triangle$}
\newcommand{\no}{\ding{55}}
\newcommand{\Ltxt}{\mathcal{L}_{\mathrm{txt}}}
\newcommand{\Ldec}{\mathcal{L}_{\mathrm{dec}}}
\newcommand{\Limg}{\mathcal{L}_{\mathrm{img}}}
\newcommand{\E}{\mathbb{E}}
\newcommand{\appref}[2]{Appendix~\ref{#1} \cref{#2}}
\newcolumntype{Y}{>{\raggedright\arraybackslash}X}
\newcolumntype{L}[1]{>{\raggedright\arraybackslash}p{#1}}
\setlist{itemsep=1pt,topsep=3pt,parsep=1pt}
\hypersetup{colorlinks=true,linkcolor=blue!55!black,citecolor=blue!55!black,urlcolor=blue!55!black}
\definecolor{hlA}{HTML}{D6336C}
\definecolor{hlB}{HTML}{7048E8}
\definecolor{hlC}{HTML}{0B7285}
\definecolor{hlG}{HTML}{868E96}
\definecolor{findbg}{HTML}{EAF4F1}
\newcommand{\finding}[2]{\par\smallskip\noindent\colorbox{findbg}{\parbox{\dimexpr\linewidth-2\fboxsep\relax}{\textbf{#1}\ #2}}\par\smallskip}
\definecolor{promptframe}{HTML}{3B7F73}
\definecolor{promptbg}{HTML}{F6FAF9}
\newlength{\promptwidth}

\title{DRAFT: Detail Representations as Flow-generated\\ continuous Text-latents for Image Generation}

\author{%
  \resizebox{0.97\textwidth}{!}{\bfseries
  Bingyin Mei\textsuperscript{1}\enspace
  Alexander Ye\textsuperscript{1}\enspace
  Aziel Huang\textsuperscript{1}\enspace
  Kaiqi Liu\textsuperscript{2}\enspace
  Haoqin Hong\textsuperscript{3,4}\enspace
  Yuzhuo Chen\textsuperscript{3}\enspace
  Weibang Wang\textsuperscript{1}}\\[2pt]
  \resizebox{0.94\textwidth}{!}{\textbf{Yifan Dai\textsuperscript{5}}\quad
  \textbf{Jun Huang\textsuperscript{6}}\quad
  \textbf{Jie Huang\textsuperscript{2}}\quad
  \textbf{Chen Gong\textsuperscript{7}}\quad
  \textbf{Peiling Liu\textsuperscript{8}}\quad
  \textbf{Jiahao Yuan\textsuperscript{9}}\quad
  \textbf{Jialin Li}}\\[4pt]
  {\normalfont\fontsize{8.6835}{10.5}\selectfont \textsuperscript{1}Tsinghua University\quad \textsuperscript{2}Peking University\quad \textsuperscript{3}University of Science and Technology of China}\\[0pt]
  {\normalfont\fontsize{8.6835}{10.5}\selectfont \textsuperscript{4}City University of Hong Kong\quad \textsuperscript{5}Shanghai Jiao Tong University\quad \textsuperscript{6}University of Electronic Science and Technology of China}\\[0pt]
  {\normalfont\fontsize{8.6835}{10.5}\selectfont \textsuperscript{7}Fudan University\quad \textsuperscript{8}Xi'an Jiaotong University\quad \textsuperscript{9}East China Normal University}\\[4pt]
  {\normalfont\normalsize \textbf{Code:}~\url{https://github.com/wolfvoid/DRAFT}}%
}
\date{\vspace{-30pt}}

\renewcommand{\headeright}{}
\renewcommand{\undertitle}{\mbox{}\vspace{-20pt}}
\renewcommand{\shorttitle}{DRAFT: Detail Representations as Flow-generated continuous Text-latents}

\hypersetup{
pdftitle={DRAFT: Detail Representations as Flow-generated continuous Text-latents for Image Generation},
pdfauthor={Bingyin Mei, Alexander Ye, Aziel Huang, Kaiqi Liu, Haoqin Hong, Yuzhuo Chen, Weibang Wang, Yifan Dai, Jun Huang, Jie Huang, Chen Gong, Peiling Liu, Jiahao Yuan, Jialin Li},
pdfsubject={cs.CV},
pdfkeywords={text-to-image generation, prompt expansion, continuous text generation, pixel-space image generation, flow matching},
}

\begin{document}
\maketitle

\begin{abstract}
Prompt expansion for text-to-image generation typically decodes text first and re-encodes it for the image generator.
We present DRAFT (\textbf{D}etail \textbf{R}epresentations \textbf{A}s \textbf{F}low-generated continuous \textbf{T}ext-latents), which generates a detailed description $D$ directly in the continuous space of a frozen text encoder and feeds it alongside the prompt $P$ into a pixel-space image flow within one shared model, reading $D$ out as text only when needed.
A single backbone with 956M trainable parameters performs continuous description generation, parallel text read-out, and pixel-space image synthesis without an external generative language model or a VAE.
We train DRAFT for 400k steps on over 23M curated prompt--detail--image triples; to improve image synthesis with few-step sampled descriptions, we branch \DR for the final 50k steps by conditioning part of its image training on descriptions sampled online by the model.
With 100 text steps, DRAFT scores 81.87 on DPG-Bench and 64.46 on GenEval; with eight text steps, \DR reaches 84.57 and 69.02 and cuts end-to-end latency by 32\% on a single A800.
At the default sampling budgets, the continuous description and its re-encoded text read-out produce closely matched prompt-following scores, allowing users to inspect and edit the description in text to steer visual details before synthesis. For \DR, more text steps can improve word retention without improving GenEval.
The code and annotations for all eight source datasets are publicly available via \href{https://github.com/wolfvoid/DRAFT}{\texttt{github.com/wolfvoid/DRAFT}}.
\end{abstract}


\newlength{\tw}\newlength{\tg}
\setlength{\tg}{1.6pt}
\setlength{\tw}{\dimexpr(\textwidth-5\tg)/6\relax}
\newcommand{\timg}[4][1]{%
	\node[anchor=north west, inner sep=0pt, outer sep=0pt] at ({#2*(\tw+\tg)}, {-#3*(\tw+\tg)})
		{\includegraphics[width=\dimexpr#1\tw+#1\tg-\tg\relax, height=\dimexpr#1\tw+#1\tg-\tg\relax]{figures/teaser/t#4.jpg}};}
\begin{figure}[h]
	\centering
	\begin{tikzpicture}[x=1pt, y=1pt]
		\timg[2]{0}{0}{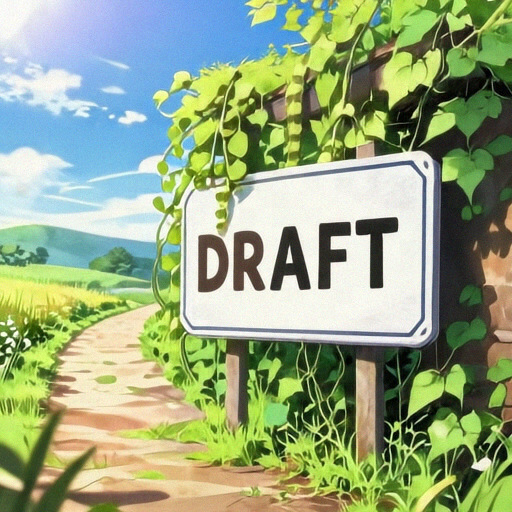}\timg{2}{0}{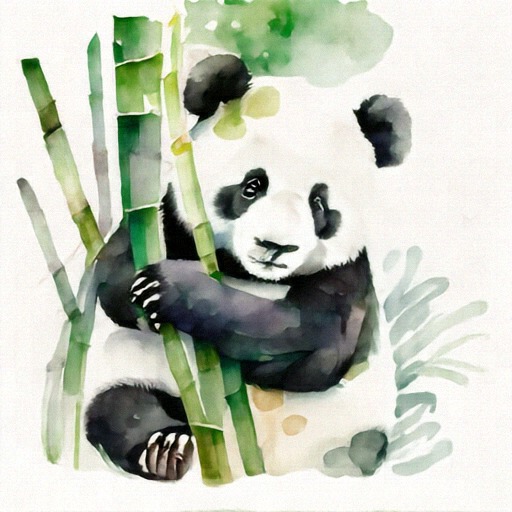}\timg{3}{0}{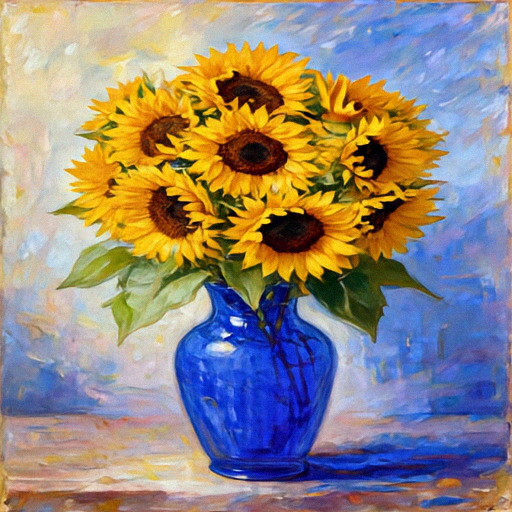}\timg{4}{0}{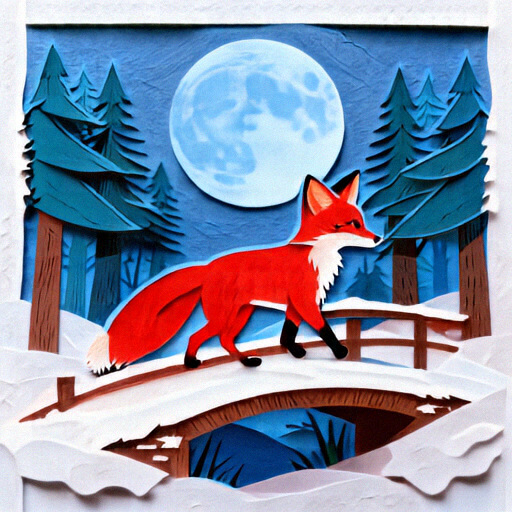}\timg{5}{0}{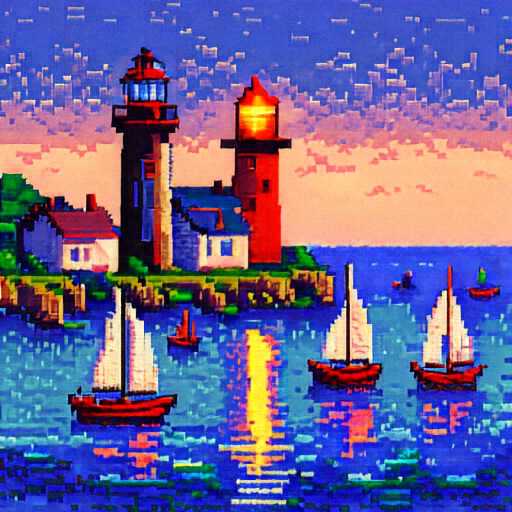}
		\timg{2}{1}{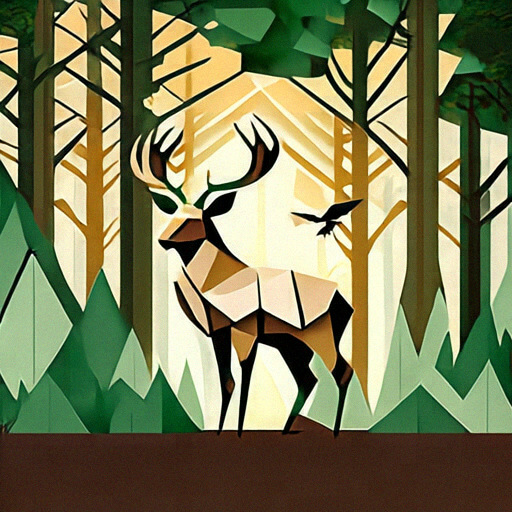}\timg{3}{1}{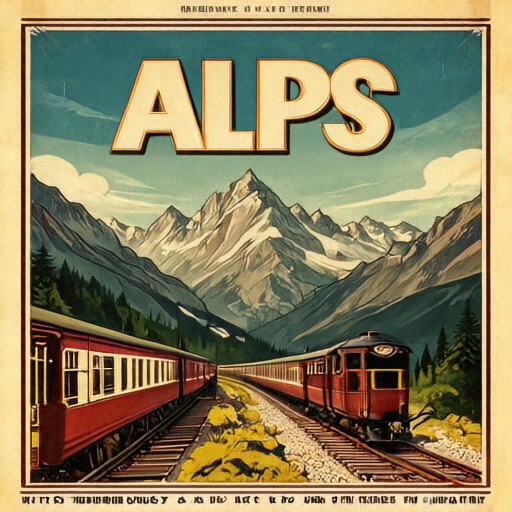}\timg{4}{1}{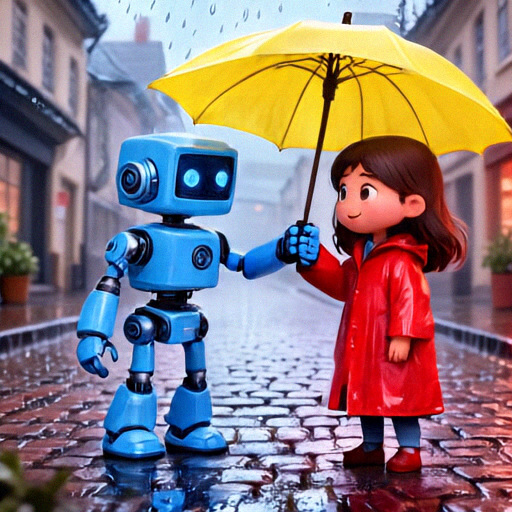}\timg{5}{1}{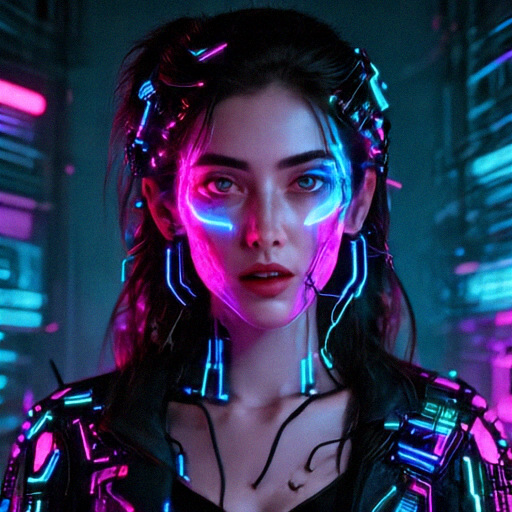}
		\timg{0}{2}{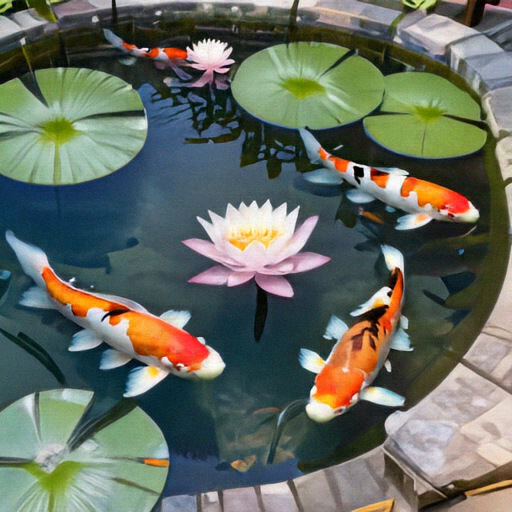}\timg{1}{2}{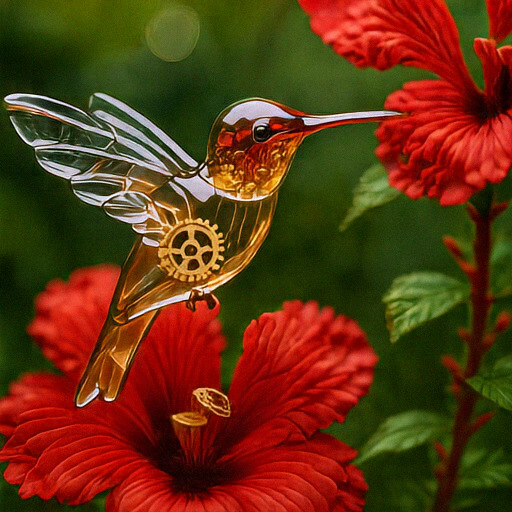}\timg{2}{2}{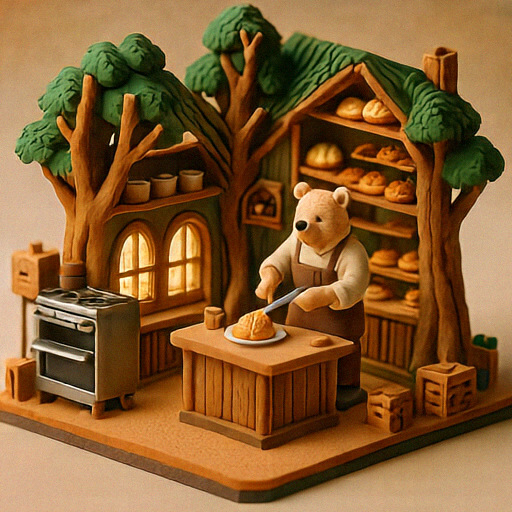}\timg{3}{2}{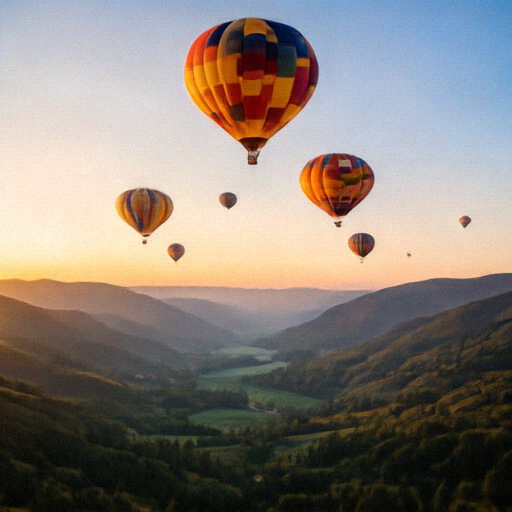}\timg{4}{2}{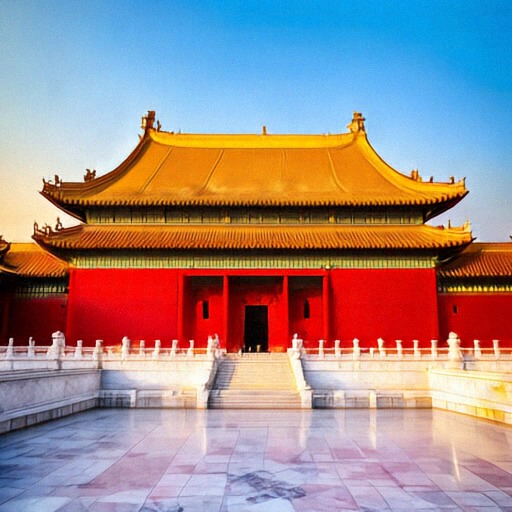}\timg{5}{2}{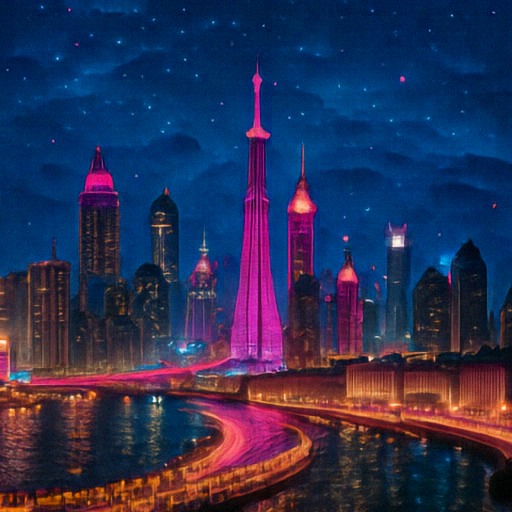}
		\timg{0}{3}{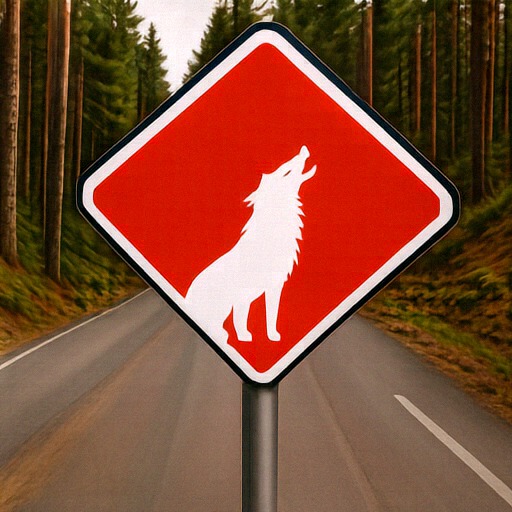}\timg{1}{3}{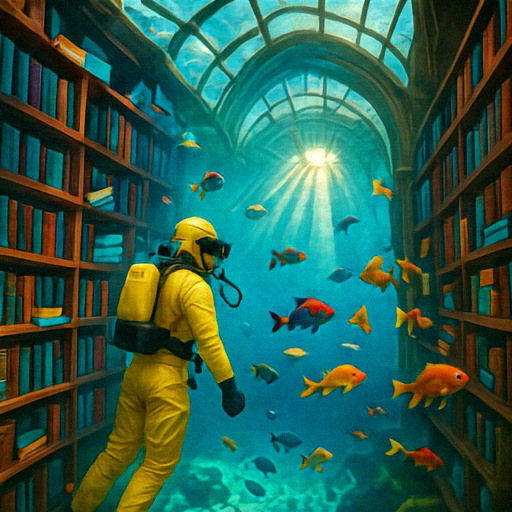}\timg{2}{3}{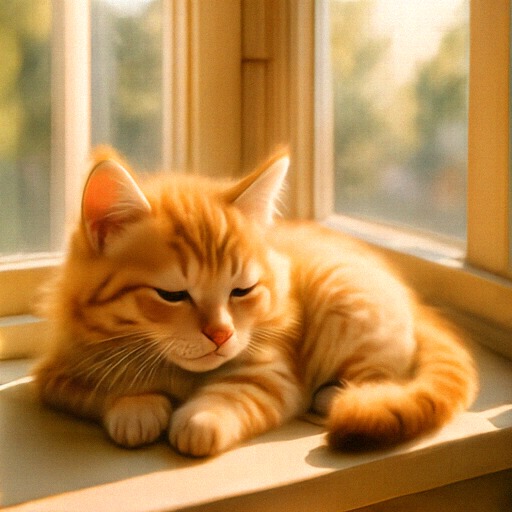}\timg{3}{3}{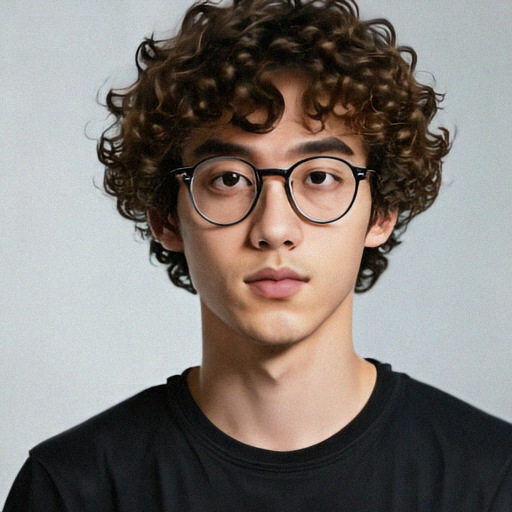}\timg{4}{3}{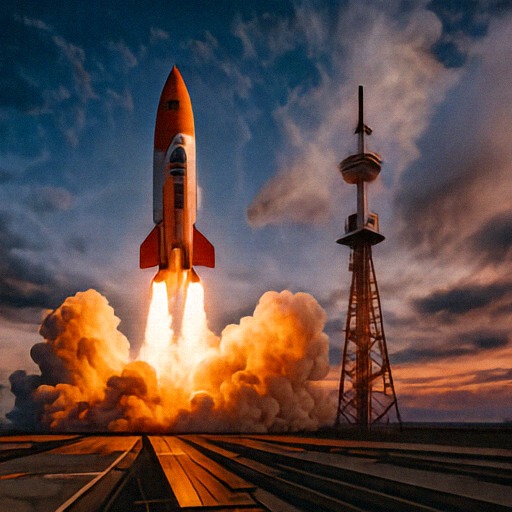}\timg{5}{3}{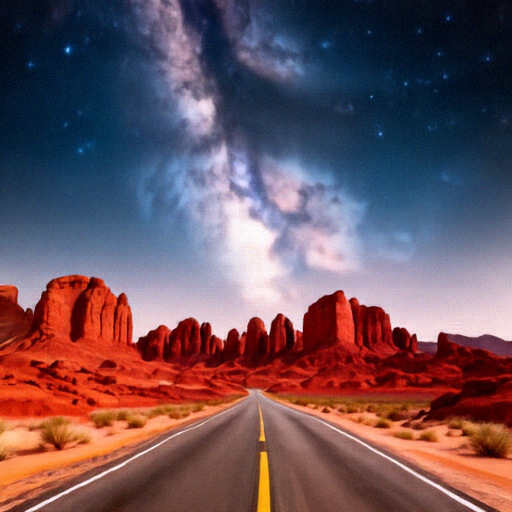}
	\end{tikzpicture}
	\caption{\textbf{Samples from DRAFT and \DR at $512{\times}512$.} Every image is generated from the prompt alone by the full continuous pipeline, in which the text flow samples a continuous description $D$ that conditions the pixel-space image flow directly. Both models use their default configurations. The prompt of each image is listed in \appref{app:teaser}{tab:j2}.}
	\label{fig:teaser}
\end{figure}

\section{Introduction}
\label{sec:intro}

A prompt admits many plausible images: ``A small bird standing on a tree branch'' leaves unspecified the bird's color, the tree species, and the camera angle.
Prompt expansion fills in these choices while keeping core requirements such as ``bird'' and ``branch''.
Standard pipelines rely on an external language model trained apart from the image generator \citep{betker2023dalle3}, writing a longer description token by token before re-encoding it for image synthesis, whereas methods that pass continuous language-model hidden states to the image generator avoid re-encoding \citep{koh2023gill,pan2025metaqueries} yet cannot read or edit their intermediate state as text.
\emph{Can one image model generate a detailed description directly in continuous space for synthesis, while still allowing users to read and edit it as text?}

DRAFT realizes this inside the representation space of a frozen text encoder.
Given a prompt $P$, a shared backbone first samples a detailed continuous description $D$, then generates an image conditioned on both $P$ and $D$.
For the bird prompt, $D$ might specify red plumage and a close-up view of the bird on the branch.
To inspect the description, a user can read $D$ out as text in one parallel pass.
Users can edit this text and re-encode it to replace $D$.
To see how the expanded description influences the image when it conflicts with the prompt, we vary $D$ while holding the prompt and image seed fixed.
In \cref{fig:editmain}, replacing ``bird'' with ``squirrel'' in the read-out produces a squirrel despite the original request for a bird.

Generating $D$ before the image adds to inference time.
Using fewer text sampling steps reduces this cost but can hurt image quality.
During base training, the image branch receives reference descriptions paired with the training images. At inference, it receives the model's own descriptions. We therefore investigate whether the image branch can learn to use descriptions generated in just a few steps.
We organize our evaluation around three questions.

\textbf{RQ1: Can one flow-matching backbone generate a decodable continuous description and a pixel-space image, and at what quality?} (\cref{sec:rq1})

\textbf{RQ2: What practical value does a readable continuous description $D$ bring to image generation?} (\cref{sec:rq2})

\textbf{RQ3: Can we further improve generation efficiency and image quality with fewer text steps, and how does this affect the control offered by the description?} (\cref{sec:rq3})

\paragraph{Contributions.}
\begin{itemize}[leftmargin=*]
	\item \textbf{Unified continuous text expansion and pixel-space image generation.}
	One shared backbone learns the continuous text flow, parallel text read-out, and pixel-space image flow, allowing expanded descriptions to condition synthesis directly while sharing weights and conditioning slots across continuous and text interfaces (\cref{sec:method}). With image weights fixed, the built-in text flow achieves GenEval scores comparable to those of two external prompt expanders, without requiring a separate generative language model (\cref{sec:extexp}).
	\item \textbf{DRAFT-PDI dataset and pipeline.}
	We curate 23.6M Prompt--Detail--Image triples from eight sources by preserving paired fields, condensing missing Prompts, expanding missing Details from captions and images, and verifying every generated field, adding about 5.40M Details and 4.12M Prompts (\cref{sec:pdi}).
	\item \textbf{Few-step prompt expansion for image synthesis.}
	We introduce \DR by incorporating model-sampled descriptions into late-stage image training. At eight text steps, \DR improves GenEval by 10.00 points over DRAFT with only a 0.30 percentage point difference in full lexical retention (\cref{sec:rq3}).
\end{itemize}

\begingroup
\setlength{\parskip}{3pt}
\setlength{\baselineskip}{10.55pt}
\setlength{\textfloatsep}{13pt}
\section{Related Work}
\label{sec:related}

\subsection{Unified multimodal generation}
\label{sec:related_unified}

Unified models generating both text and images in one network differ along two axes: text modelling and image representation (\cref{tab:taxonomy}). Our goal is to generate an editable description and use its continuous representation to synthesize pixels within the same backbone.

\begin{table}[t]
	\caption{\textbf{Unified text-and-image models classified by each work's main configuration} (citations in the text). Show-o generates image tokens via discrete diffusion; MF-1 and JUICE also evaluate raw pixels in ablations.}
	\label{tab:taxonomy}
	\centering
	\small
	\setlength{\tabcolsep}{3pt}
	\begin{tabularx}{\textwidth}{@{}L{0.215\textwidth} Y L{0.15\textwidth} L{0.20\textwidth} Y@{}}
		\toprule
		& Discrete & \multicolumn{3}{c}{Continuous representations} \\
		\cmidrule(lr){2-2}\cmidrule(l){3-5}
		Text modelling & Visual tokens & Visual embeddings & VAE latents & RGB pixels \\
		\midrule
		Discrete autoregressive & SEED-LLaMA, Emu3, Show-o, Janus & Emu & Transfusion, JanusFlow, Show-o2 & Representation Forcing, Tuna-2, PixelUMM \\
		\addlinespace
		Discrete diffusion & UniDisc, MMaDA, Intern Lumina U2 & --- & D-DiT, LLaDA-o & --- \\
		\addlinespace
		Discrete flow & FUDOKI, NExT-OMNI, UniDFlow & --- & OneFlow, FullFlow & --- \\
		\addlinespace
		Continuous diffusion/flow & --- & MF-1, JUICE & UniDiffuser, OmniFlow & \textbf{DRAFT (ours)} \\
		\bottomrule
	\end{tabularx}
\end{table}

\paragraph{Text modelling (rows).}
\emph{Discrete autoregressive} models predict text tokens sequentially, as in SEED-LLaMA, Emu, Emu3, Show-o, and Janus \citep{ge2023seed,sun2023emu,wang2024emu3,xie2024showo,wu2024janus}, Transfusion, JanusFlow, and Show-o2 \citep{zhou2024transfusion,ma2025janusflow,xie2025showo2}, and Representation Forcing, Tuna-2, and PixelUMM \citep{wang2026repforcing,liu2026tuna2,wei2026pixelumm}.
\emph{Discrete diffusion} generates all token positions in parallel via iterative denoising, as in UniDisc, MMaDA, and Intern Lumina U2 \citep{swerdlow2025unidisc,yang2025mmada,yu2026luminau2}, and in D-DiT and LLaDA-o \citep{li2025dualdiffusion,you2026lladao}.
\emph{Discrete flow} applies parallel flow matching over discrete states, as in FUDOKI, NExT-OMNI, and UniDFlow \citep{wang2025fudoki,luo2025nextomni,susladkar2026unidflow}, or insertion-based discrete flows in OneFlow and FullFlow \citep{nguyen2025oneflow,bill2026fullflow}.
\emph{Continuous diffusion or flow} denoises continuous text vectors and decodes tokens only at read-out, either on joint text latents in UniDiffuser and OmniFlow \citep{bao2023unidiffuser,li2025omniflow} or in a pretrained text-encoder space in MF-1 and JUICE \citep{tao2026multimodalflow,li2026juice}.

\paragraph{Image representation and position of DRAFT.}
On the image side, the same text-modelling approaches have been paired with discrete visual tokens, pretrained visual features, VAE latents, or RGB pixels (\cref{tab:taxonomy}).
DRAFT pairs continuous text flow with direct pixel generation: the description it samples conditions the image and can also be read back as text.

\subsection{Pixel-space image generation}
\label{sec:related_pixel}

Direct pixel-space generation removes the separately trained autoencoder required by latent diffusion models \citep{peebles2023dit,podell2023sdxl,esser2024sd3,chen2023pixart}.
Simple diffusion and RIN train high-resolution pixel diffusion without latents or cascades \citep{hoogeboom2023simple,jabri2022rin}, and JiT demonstrates that large-patch Transformers directly predicting clean pixels are strong generators without tokenizers or pre-training \citep{li2025jit}.
PixelFlow, PixelDiT, PixNerd, DeCo, PixelGen, and Latent Forcing further advance this direction through cascaded flows, pixel-level decoders, perceptual losses, and joint latent--pixel modelling \citep{chen2025pixelflow,yu2025pixeldit,wang2025pixnerd,ma2025deco,ma2026pixelgen,baade2026latentforcing}.
MiniT2I builds a pixel-space flow-matching text-to-image model on MM-JiT using pretrained text embeddings as in-context conditioning \citep{wang2026minit2i}; DRAFT adopts this MiniT2I pixel-space formulation for its image branch.

\subsection{Continuous and diffusion text generation}
\label{sec:related_text}

Diffusion has been applied to text both in continuous spaces---word embeddings, the vocabulary simplex, and pretrained encoder latents \citep{li2022diffusionlm,han2022ssdlm,dieleman2022cdcd,strudel2022sed,lovelace2022ld4lg,shabalin2025tencdm}---and directly over discrete states \citep{austin2021d3pm,lou2023sedd,sahoo2024mdlm}.
ELF learns a continuous embedding flow that remains continuous until the final step and decodes to tokens via a shared-weight network \citep{hu2026elf}, while recent analysis shows that simple continuous-state read-outs can diverge from downstream decisions \citep{du2026elfdecode}.
DRAFT follows ELF for its text flow and parallel read-out, feeds the continuous state before read-out directly as the image-branch condition, and empirically checks agreement between the continuous and re-encoded interfaces.

\subsection{Continuous conditioning and prompt expansion}
\label{sec:related_cond}

One line of work passes continuous representations to an image generator: unCLIP factors text-to-image synthesis through a diffusion prior over continuous CLIP image embeddings alongside an optional direct caption path \mbox{\citep{ramesh2022unclip}}, GILL and MetaQueries connect language-model hidden states or learnable queries to diffusion \citep{koh2023gill,pan2025metaqueries}, CrossFlow maps cross-modal distributions via flow matching \citep{liu2025crossflow}, LatentMorph reasons in continuous latent space during generation \citep{chen2026latentmorph}, and Think-Then-Generate conditions diffusion on encoder states of rewritten prompts \citep{kou2026thinkgen}.
A second line enriches prompts explicitly as text: DALL$\cdot$E 3 upsamples captions with GPT-4 \citep{betker2023dalle3}, Promptist, BeautifulPrompt, and Prompt Expansion learn text-based query expansion \citep{hao2022promptist,cao2023beautifulprompt,datta2024promptexpansion}, ELLA and LLM4GEN attach language-model adapters \citep{hu2024ella,liu2024llm4gen}, RPG and LMD plan layouts with language models \citep{yang2024rpg,lian2023lmd}, and concurrent Draw and Tell decodes readable descriptions alongside image generation \citep{khan2026drawandtell}.
DRAFT bridges both lines in one model: unlike unCLIP's visual latent or Draw and Tell's concurrent readout, it samples a continuous state inside the frozen text-encoder space before image synthesis, where one set of weights conditions pixels and reads out editable text.
\par
\endgroup
\section{Method}
\label{sec:method}

\begin{figure}[t]
	\centering
	\includegraphics[width=\textwidth, trim=13pt 95.5pt 13pt 61.5pt, clip]{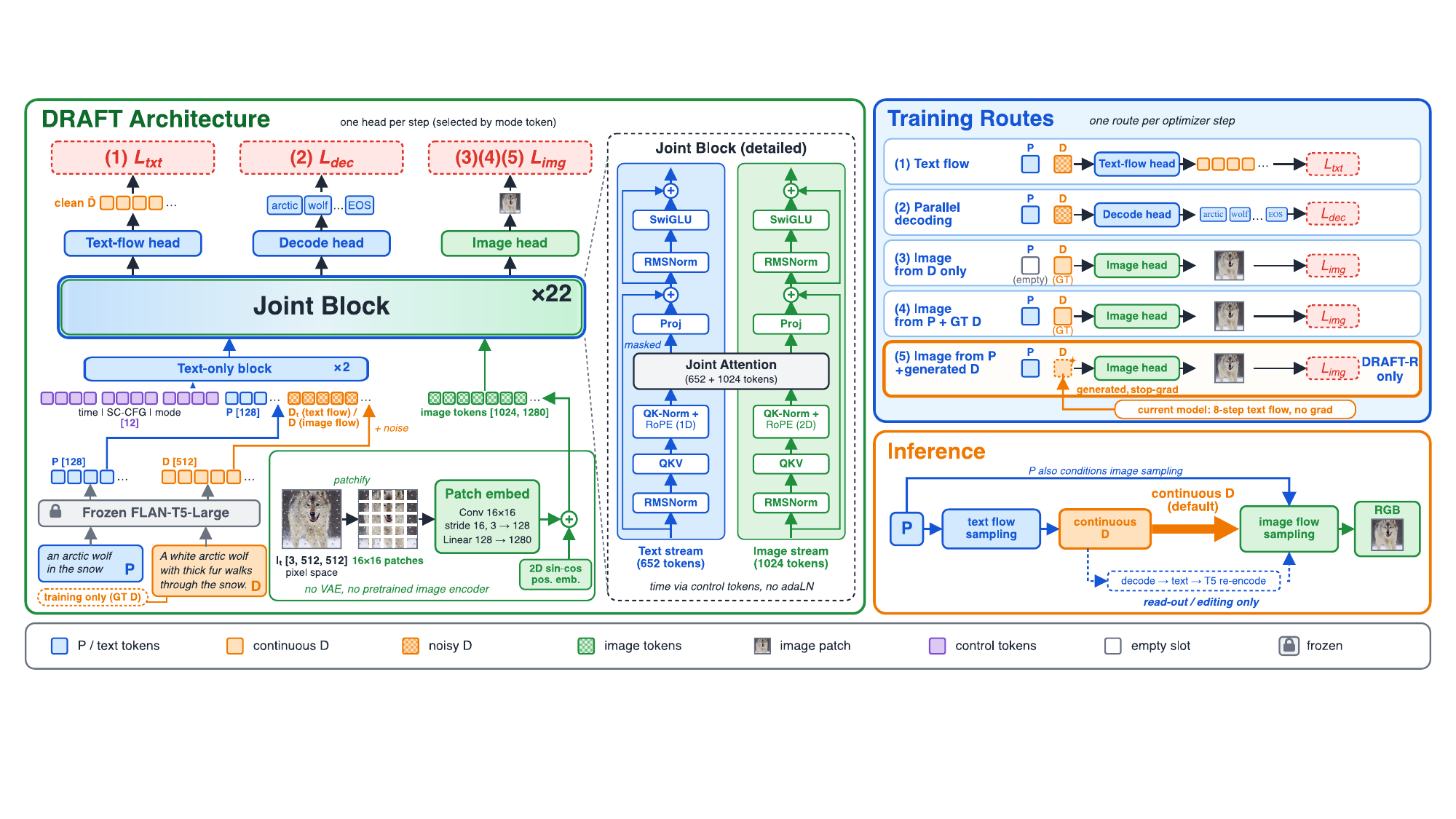}
	\caption{\textbf{DRAFT overview.} \emph{Left:} shared backbone and three prediction heads. \emph{Centre:} a joint block connecting text and image tokens. \emph{Top~right:} five training routes (\appref{app:impl}{tab:routes}). The numbers above each head identify its routes. \emph{Bottom~right:} inference uses $D$ directly (solid) or decodes it for inspection or editing before re-encoding the text (dashed).}
	\label{fig:arch}
\end{figure}

\subsection{From a prompt to an image}
\label{sec:interface}

One prompt admits many detailed image descriptions. DRAFT samples a continuous description $D$ from the prompt (\emph{prompt expansion}), then generates an RGB image $I$ from the prompt and $D$.

Let $E$ be a frozen FLAN-T5-Large encoder \citep{chung2022flant5} followed by fixed per-channel standardization shared across prompts and descriptions to match the unit variance of the text noise.
We encode prompts as $P=E(\text{Prompt})\in\mathbb R^{128\times1{,}024}$ and reference descriptions as $D_0=E(\text{Detail})\in\mathbb R^{512\times1{,}024}$.
The generated $D$ has the same shape as $D_0$. One backbone with parameters $\theta$ models both distributions
\[
    D\sim p_\theta(D\mid P), \qquad I\sim p_\theta(I\mid P,D).
\]
The direct path from $P$ lets the image generator use prompt details that $D$ omits.

\paragraph{Two ways to use the description.}
The default \emph{continuous interface} passes $D$ directly to the image flow (\cref{fig:arch}).
For the \emph{text interface}, a parallel read-out predicts a token at every description position in one pass, yielding text $d$ up to the first end-of-sequence token (EOS).
The user can inspect $d$ or edit it to obtain $d'$.
Since $D$ lives in the encoder's representation space, $E(d)$ or $E(d')$ fits the same input slot.
For example, changing ``bird'' to ``squirrel'' in the read-out replaces the description condition with $E(d')$ while $P$ still specifies a bird (\cref{fig:editmain}).

\newpage
\subsection{One backbone, three prediction modes}
\label{sec:structure}

DRAFT combines the continuous text flow and parallel read-out of ELF \citep{hu2026elf} with the pixel-space image flow of MiniT2I \citep{wang2026minit2i}.
A \emph{mode} specifies what the backbone predicts in one forward pass.
(i)~\textbf{Text flow} (\texttt{TEXT\_FLOW}) predicts a clean description embedding from $P$ and a noisy description. Repeated sampling steps yield $D$.
(ii)~\textbf{Parallel read-out} (\texttt{TEXT\_DECODE}) takes $P$ and $D$ and predicts a vocabulary distribution at each description position in one optional pass.
(iii)~\textbf{Image flow} (\texttt{IMAGE\_FLOW}) predicts clean RGB patches from a noisy image conditioned on $P$ and the chosen description.

\paragraph{Input sequences.}
All three modes use the text stream. \texttt{IMAGE\_FLOW} also uses an image stream (\cref{fig:arch}).
(i) The \emph{text stream} has 652 positions, with 12 control tokens followed by 128 prompt and 512 description positions.
These limits cover nearly all training texts (\cref{sec:pdi}).
FLAN-T5 masks EOS padding. DRAFT masks prompt padding and attends to all 512 description positions, with EOS targets for unused positions.
(ii) For the \emph{image stream}, we divide the noisy $512\times512$ RGB image into a $32\times32$ grid of non-overlapping $16\times16$ patches, yielding 1,024 image tokens directly from pixels without a VAE or pretrained image encoder.

\paragraph{Input projections.}
Our MM-JiT backbone \citep{wang2026minit2i} has width 1,280 (20 heads of 64 channels each).
A shared linear layer projects each 1,024-dimensional FLAN-T5 vector to this width.
A $16\times16$ convolution with stride 16 maps each image patch to 128 features, which a linear layer projects to 1,280.

\paragraph{Shared backbone.}
The text stream passes through two text-only blocks and then the text side of 22 MM-JiT blocks.
In \texttt{IMAGE\_FLOW}, joint bidirectional attention connects the two streams in each MM-JiT block, with separate projections, normalization and feed-forward layers for each stream.
We use 1D rotary embeddings for $P$ and $D$, leave the control tokens unrotated and apply 2D sinusoidal and rotary embeddings to image tokens.
The model has 956M trainable parameters, excluding the frozen encoder. See \appref{app:impl}{tab:arch} for architecture, initialization and optimization.

\paragraph{Control tokens.}
As in ELF \citep{hu2026elf}, we prepend four learned tokens each for time $t$, self-conditioning guidance scale $w$ and mode.
We extend ELF's mode tokens to include \texttt{IMAGE\_FLOW}.
Only the two text modes use the time and guidance tokens.
\texttt{TEXT\_FLOW} adds embeddings of the current denoising time $t$ and scale $w$ to their respective groups.
ELF samples $w$ during decoder training. \texttt{TEXT\_DECODE} fixes $t=1$ and $w=0$.
\texttt{IMAGE\_FLOW} keeps the mode tokens and zeros the other eight, so the backbone receives no explicit timestep \citep{wang2026minit2i}.

\paragraph{Self-conditioning.}
\texttt{TEXT\_FLOW} refines its prediction using a prior clean estimate from a preliminary pass during training (\cref{sec:routes}) or the previous step during sampling (\cref{sec:method_sampling}).
We concatenate this estimate with the noisy description at each position and project the resulting 2,048 features to 1,024 before the shared text projection (Appendix~\ref{app:impl}).
ELF's decoder applies this projection with a zero estimate \citep{hu2026elf}. \texttt{TEXT\_DECODE} and \texttt{IMAGE\_FLOW} bypass it.

\subsection{Training objectives and five routes}
\label{sec:routes}

Each prediction mode has a corresponding loss.
We train \texttt{TEXT\_FLOW} with $\Ltxt$, \texttt{TEXT\_DECODE} with $\Ldec$, and \texttt{IMAGE\_FLOW} with $\Limg$.
At each optimizer step, we sample one training route, which specifies how to construct the inputs and which loss to optimize.
The two text modes each have one route, and \texttt{IMAGE\_FLOW} has three routes with different text conditions.

For $X\in\{D,I\}$ in \texttt{TEXT\_FLOW} and \texttt{IMAGE\_FLOW}, each flow interpolates from noise at $t=0$ to the reference description $D_0$ or paired image $I_0$ at $t=1$.
We convert the clean prediction $\hat X_0$ to velocity outside the network:
\[
    \widetilde X_t=tX_0+(1-t)\epsilon,\qquad
    \hat v_X=(\hat X_0-\widetilde X_t)/h(t),\qquad h(t)=\max(1-t,0.05).
\]
Below, $\sigma$ is the sigmoid and $z\sim\mathcal N(0,1)$.

\paragraph{\texttt{TEXT\_FLOW}.}
We corrupt $D_0$ with $\epsilon_{\mathrm{txt}}\sim\mathcal N(0,\mathbf I)$ at $t=\sigma(-1.5+0.8z)$.
The reference velocity is $v_0=(D_0-\widetilde D_t)/h(t)$.
We drop the prompt with probability 0.1 per sample for classifier-free guidance (CFG).

For each sample, we draw a guidance scale $w=1+\mathrm{LogUniform}(0.5,5.0)$ and supply it to the control tokens in all three passes.
The first two passes run without gradients and differ only in their self-conditioning input.
The first uses zeros and yields $\hat D_0^{(u)}$ and velocity $v_u$. The second uses $\hat D_0^{(u)}$ and yields $v_c$.

In the training pass, $m\sim\mathrm{Bernoulli}(0.5)$ controls self-conditioning for each sample.
For $m=0$, we feed back zeros and target $v_0$.
For $m=1$, we feed back $\hat D_0^{(u)}$ and target $v_0+(1-1/w)(v_c-v_u)$.
With $\mathrm{sg}$ denoting stop-gradient,
\begin{equation}
    \label{eq:textflow}
    v^{*}=\mathrm{sg}\!\left[v_0+m(1-1/w)(v_c-v_u)\right],\qquad
    \Ltxt=\E\!\left[\frac{\lVert\hat v_D-v^{*}\rVert_2^2}{512\cdot1024}\right].
\end{equation}
The loss averages over all 512 positions and the expectation covers data, noise, $t$, $m$ and $w$.

\paragraph{\texttt{TEXT\_DECODE}.}
To mimic sampling errors, we perturb each reference position independently using $D_{\mathrm{dec}}=\lambda D_0+(1-\lambda)\epsilon_{\mathrm{dec}}$ with $\lambda=\sigma(0.8+0.8z)$.
We compute cross-entropy in parallel over 512 unshifted reference tokens $y_\ell$, including trailing EOS:
\begin{equation}
    \Ldec=\E\!\left[-\frac{1}{512}\sum_{\ell=1}^{512}\log p_\theta(y_\ell\mid D_{\mathrm{dec}},P)_\ell\right].
\end{equation}

\paragraph{\texttt{IMAGE\_FLOW}.}
For $I_0\in[-1,1]^{3\times512\times512}$, we draw $\epsilon_{\mathrm{img}}\sim\mathcal N(0,4\mathbf I)$ (noise scale 2) and $t=\sigma(-0.8+0.8z)$ following MiniT2I \citep{wang2026minit2i}.
The image loss compares the predicted velocity with the analytic velocity of the linear path:
\begin{equation}
    \Limg=\E\!\left[\frac{\lVert\hat v_I-(I_0-\epsilon_{\mathrm{img}})\rVert_2^2}{3\cdot512^2}\right].
\end{equation}
For image CFG, we drop the text condition with probability 0.1 on every image route by zeroing and masking both text slots while keeping the control tokens active.

\paragraph{Training routes.}
\Cref{fig:arch} and \appref{app:impl}{tab:routes} summarize the five routes.
Route 1 trains \texttt{TEXT\_FLOW} on noisy reference embeddings given $P$.
Route 2 trains \texttt{TEXT\_DECODE} to recover reference tokens from perturbed embeddings given $P$.
Routes 3--5 all optimize $\Limg$ through \texttt{IMAGE\_FLOW}.
Route 3 supplies $D_0$ alone and masks $P$.
Route 4 supplies both $P$ and $D_0$.
Route 5, enabled only in the final 50k steps of \DR (\cref{sec:training}), first runs \texttt{TEXT\_FLOW} without gradients to sample $D$ from $P$ using eight Euler steps at text CFG 2.
It then conditions \texttt{IMAGE\_FLOW} on $(P,D)$ to predict the paired image.
Only $\Limg$ updates the shared backbone on this route.

\subsection{Sampling}
\label{sec:method_sampling}

We integrate both flow ODEs with uniform Euler steps at $t_i=i/N$ for $i=0,\ldots,N-1$, where $N$ is the step count of the respective flow.
The sampler combines conditional and unconditional predictions for CFG outside the network.
Starting from unit Gaussian noise, \texttt{TEXT\_FLOW} runs with and without $P$ at each step.
Both passes use the same self-conditioning input, initially zero and then the preceding guided clean estimate.
We set $w=1$, outside the training range $[1.5,6.0]$. This cancels the guidance term in \cref{eq:textflow} while retaining the estimate. Prompt CFG is set separately.

\texttt{IMAGE\_FLOW} uses $D$ directly by default.
For the text interface, we decode $D$ without added noise in \texttt{TEXT\_DECODE} by parallel argmax, truncate at the first EOS if present and re-encode the optionally edited text.
The image sampler starts from $\mathcal N(0,4\mathbf I)$ and holds the chosen description and $P$ fixed.
Its unconditional CFG pass zeros and masks both slots together.

\section{Data and Training}
\label{sec:data}

\subsection{DRAFT-PDI: two levels of description for the same image}
\label{sec:pdi}

\begin{figure}[t]
	\centering
	\includegraphics[width=\textwidth, trim=11pt 142.5pt 11pt 54.5pt, clip]{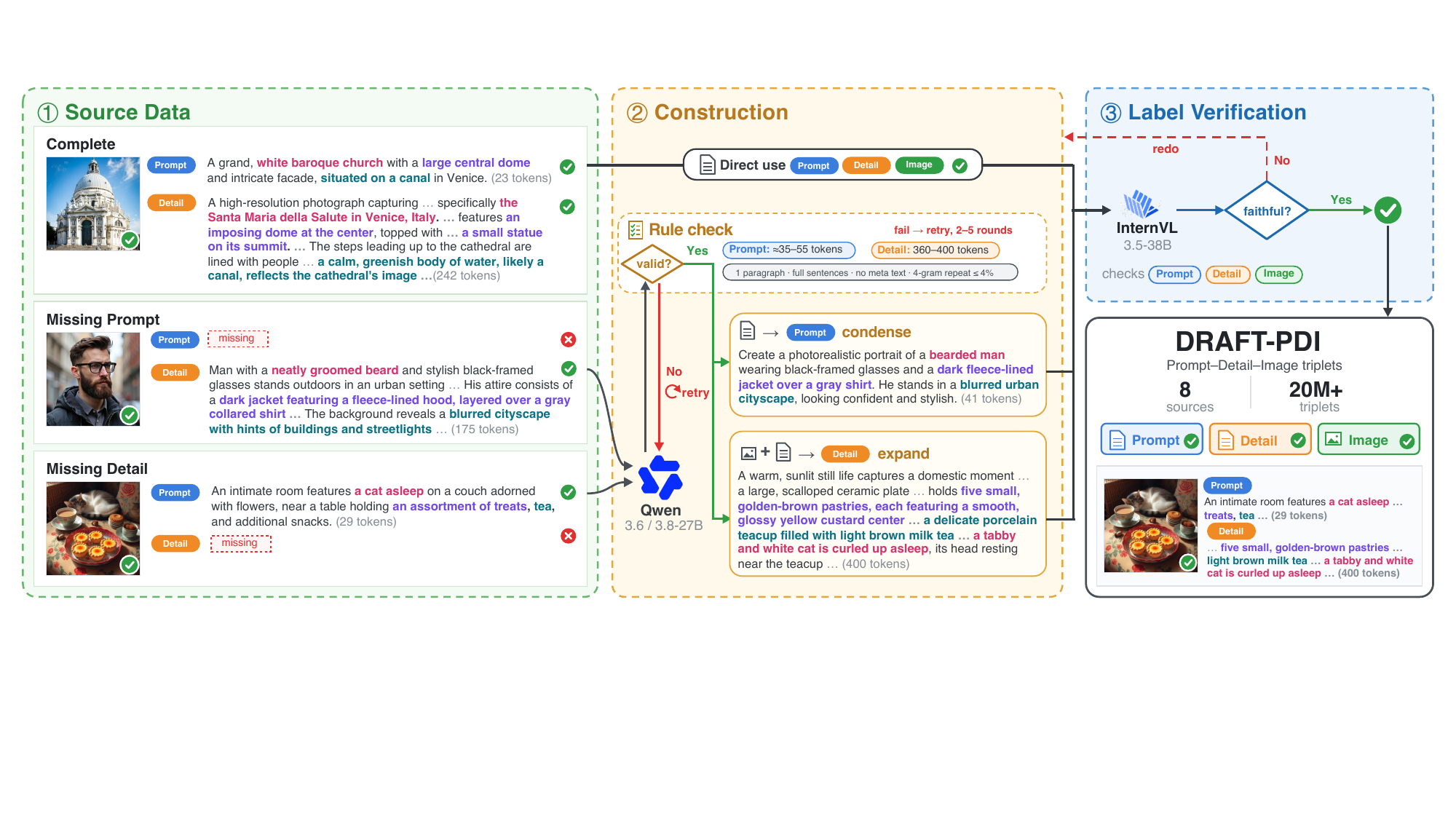}
	\caption{\textbf{Construction of DRAFT-PDI.} We generate and verify missing text fields. Matching colors highlight corresponding objects and attributes in the Prompt and Detail.}
	\label{fig:data}
\end{figure}

We curate DRAFT-PDI, a collection of Prompt--Detail--Image triples that pair each image with a short prompt and a detailed description (\cref{fig:data}). The detailed description links the two flows, serving as a target for the text flow and a condition for the image flow.
The eight sources are CC12M \citep{changpinyo2021cc12m}, synthetic \citep{egan2024dalle3captions}, DALL$\cdot$E 3 Discord \citep{laion2023dalle3discord}, FLUX-Reason-6M \citep{fang2025fluxreason}, fine-t2i \citep{ma2026finet2i}, JourneyDB \citep{sun2023journeydb}, BLIP3o-60k \citep{chen2025blip3o}, and ShareGPT-4o \citep{chen2025sharegpt4o}.
Where a source already has a short and a long text, we keep the original fields.
Where the Detail is missing, we expand the original caption with the help of the image; where the Prompt is missing, we condense the existing description.
Both are done with Qwen3.6-27B and Qwen3.8-27B \citep{qwen2026qwen36,qwen2026qwen38}, and every generated field passes a rule check (length bounds, single-paragraph formatting, no meta text, and 4-gram repeat $\le 4\%$, with 2--5 retries) and an automated visual faithfulness check with InternVL3.5-38B \citep{wang2025internvl35} against the image; samples that fail either check after retries are discarded (\cref{fig:data}).

The construction yields 23.6M triples, which we call DRAFT-PDI-full across all eight sources. We add about 5.40M Details and 4.12M Prompts.

With the limits in \cref{sec:structure}, 99.77\% of Prompts and 99.99\% of Details fit without truncation (\cref{tab:lengths}).
\Cref{tab:data} lists source sizes and field provenance, and Appendix~\ref{app:prompts} gives the annotation instructions.
Subject to each source's license, we release the sample identifiers and the text fields added in DRAFT-PDI-full, while images remain distributed by the original sources (Appendix~\ref{app:release}).

\subsection{Training and cost}
\label{sec:training}

\begin{figure}[t]
	\centering
	\includegraphics[width=\textwidth]{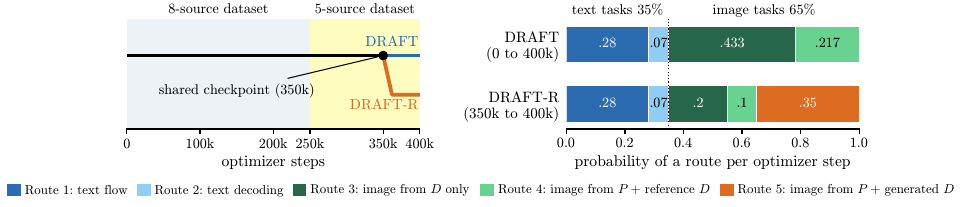}
	\caption{\textbf{Training schedule.} \emph{Left:} DRAFT and \DR share the first 350k steps. \emph{Right:} sampling probabilities for the five routes. \DR introduces Route~5 in the final 50k steps.}
	\label{fig:schedule}
\end{figure}

DRAFT is trained for 400k optimizer steps on 8 B300 GPUs with a global batch size of 1,024, AdamW \citep{loshchilov2017adamw}, and a learning rate of $10^{-4}$.
\Cref{fig:schedule} shows the training schedule and the sampling probabilities for the five routes (\appref{app:setup}{tab:routes}).
At 250k steps, we switch from all eight sources to the five-source subset (\appref{app:data}{tab:data}).
Text tasks account for 35\% of updates and image tasks for 65\%.

\label{sec:cost}
The extra text rollout in Route 5 makes the final 50k steps of \DR about 41\% longer than those of DRAFT, increasing total training cost by 5.5\% from 1,749.5 to 1,845.8 GPU$\cdot$h.
\appref{app:cost}{tab:cost} reports the cost of each training segment, and \appref{app:cost}{tab:exposure} the sample exposure by modality.

\section{Experiments}
\label{sec:exp}

\subsection{Setup}
\label{sec:protocol}

\paragraph{Inference settings.}
We evaluate the EMA weights of the 400k checkpoints at $512 \times 512$ with 100 Euler image steps, image CFG 6, and text CFG 2 \citep{ho2022cfg}, adopting the 100-step image sampling and CFG setting of MiniT2I \citep{wang2026minit2i} alongside single-factor step and CFG ablations in \appref{app:sampling}{tab:o2,tab:o3}.
By default, DRAFT samples the description in 100 text steps and \DR in eight (\appref{app:protocol}{tab:protocol}).

\paragraph{Benchmark settings.}
DRAFT samples a continuous description that directly conditions image generation. We test prompt following on both short and long prompts.
GenEval \citep{ghosh2023geneval} stands for the short side: 553 template prompts with objects, counts, colors, and positions, yielding 2,212 images at 4 images per prompt and reported as the mean of its six categories.
DPG-Bench \citep{hu2024ella} and TIIF-Bench \citep{wei2025tiifbench} stand for the long side: DPG-Bench asks about every element of 1,065 dense descriptions, and TIIF-Bench scores the same 277 items written short and long.
GenAI-Bench \citep{li2024genaibench} adds compositional skills, from attributes and relations to counting, comparison, and negation, with VQAScore \citep{lin2024vqascore}.
The generated descriptions are measured on 512 prompts, each paired with a reference description.
Examples are in \cref{fig:teaser} (prompts in \appref{app:teaser}{tab:j2}) and \appref{app:gallery}{fig:gallery}, and Appendix~\ref{app:protocol} gives the protocol.

\subsection{RQ1: One shared model generates the description, the read-out, and the image}
\label{sec:rq1}

\finding{Finding 1.}{One set of trainable weights generates a continuous description, reads it out as text, and generates the image in pixel space. DRAFT retains all checked terms about as often as the reference descriptions. On both DPG-Bench and GenAI-Bench, DRAFT outperforms four of the five image-only baselines that generate in pixel space (\cref{tab:main}). Its largest gap to MiniT2I-L/16 on GenEval is in relative object placement.}

\begin{table}[t]
	\caption{\textbf{Prompt-following scores on four image-generation benchmarks.}$^{\dagger}$ marks a score reported by the model authors. We evaluated the remaining scores locally. Parameter counts exclude the text encoder. $^{a}$\,VQAScore $\times 100$. $^{b}$\,Mean of nine sub-attributes $\times 100$ on short (S) and long (L) prompts. See \appref{app:bench}{tab:e1,tab:e2,tab:e4,tab:n1} for the breakdown by category.}
	\label{tab:main}
	\centering
	\small
	\setlength{\tabcolsep}{4pt}
	\begin{tabular*}{\linewidth}{@{\extracolsep{\fill}}l c c c c c c@{}}
		\toprule
		Model & Parameters & Text steps & DPG-Bench \up & GenEval \up & GenAI-Bench$^{a}$ \up & \shortstack{TIIF-Bench (S / L)$^{b}$ \up} \\
		\midrule
		PixelFlow-XL/4 & 882M & --- & 77.93\rlap{$^{\dagger}$} & 60.00\rlap{$^{\dagger}$} & 58.52 & 49.09 / 49.48 \\
		PixNerd-XXL/16 & 1.2B & --- & 80.90\rlap{$^{\dagger}$} & 73.00\rlap{$^{\dagger}$} & 71.17 & 59.90 / 59.56 \\
		PixelGen-XXL/16 & 1.1B & --- & 79.69 & 80.63 & 68.38 & 55.69 / 60.00 \\
		DeCo-XXL/16 & 1.1B & --- & 81.40\rlap{$^{\dagger}$} & \underline{83.09} & 69.42 & 60.89 / 58.67 \\
		MiniT2I-L/16 & 912M & --- & \textbf{85.30} & \textbf{86.10} & \textbf{78.27} & \textbf{67.40} / \textbf{67.06} \\
		\midrule
		DRAFT (ours) & 956M & 100 & 81.87 & 64.46 & 72.73 & 59.54 / 61.20 \\
		\DR (ours) & 956M & 8 & \underline{84.57} & 69.02 & \underline{75.32} & \underline{63.05} / \underline{61.21} \\
		\bottomrule
	\end{tabular*}
\end{table}

\begin{table}[t]
	\caption{\textbf{Description quality on 512 prompts.} Full retention is the fraction of the 329 prompts with a color, count, or position requirement for which the description retains every checked term.}
	\label{tab:freetext}
	\centering
	\small
	\setlength{\tabcolsep}{4pt}
	\begin{tabular*}{\linewidth}{@{\extracolsep{\fill}}l c c c c c c@{}}
		\toprule
		Text & Text steps & With EOS & Mean length (T5 tokens) & BLEU \up & ROUGE-L \up & Full retention \\
		\midrule
		Reference description & --- & --- & 319.8 & --- & --- & 78.1\% \\
		DRAFT (ours) & 100 & 512 / 512 & 312.5 & 10.41 & 26.35 & 80.5\% \\
		\DR (ours) & 8 & 511 / 512 & 324.0 & 8.42 & 24.69 & 66.9\% \\
		\bottomrule
	\end{tabular*}
\end{table}

\paragraph{Compared models.}
We place the image generation ability of DRAFT among representative text-to-image models that generate in pixel space at $512 \times 512$: PixelFlow-XL/4 \citep{chen2025pixelflow}, PixNerd-XXL/16 \citep{wang2025pixnerd}, PixelGen-XXL/16 \citep{ma2026pixelgen}, DeCo-XXL/16 \citep{ma2025deco}, and MiniT2I-L/16 \citep{wang2026minit2i}.
Scores are evaluated locally from the public weights where we ran the model, MiniT2I-L/16 with the same image settings as ours, and are otherwise taken from the papers.
MiniT2I-L/16 shares the same MM-JiT backbone family, serving as an image-only reference.

\paragraph{Image generation.}
End-to-end pixel-space generation conditioned on the model's own sampled $D$ is competitive with dedicated pixel-space generators, particularly on dense and compositional prompts (\cref{tab:main}).
DRAFT scores above all image-only baselines except MiniT2I-L/16 on DPG-Bench (81.87), GenAI-Bench (72.73), and long-prompt TIIF-Bench (61.20). On the short version of the same TIIF-Bench items, DRAFT also trails DeCo and PixNerd (\appref{app:bench}{tab:e4}).
On DPG-Bench, DRAFT nearly matches MiniT2I-L/16 on relation questions (93.33 vs.\ 93.44), with a larger gap on global questions (78.72 vs.\ 81.46, \appref{app:rq1}{tab:e2}).
DRAFT scores 64.46 in GenEval, ahead of PixelFlow but behind others. Appendix~\ref{app:genai} (\cref{tab:n1}) reports CLIPScore and aesthetic scores.

\paragraph{Description generation.}
\label{sec:freetext}
On noised reference representations $D_0$, the decoding head recovers content tokens with 99.99\% per-token accuracy.
Given only $P$ (\cref{tab:freetext}; \appref{app:readouts}{tab:i1,tab:i2,fig:pdi_rollouts}), all 512 DRAFT descriptions end with EOS and average 312.5 tokens against 319.8 for the references.
Because a prompt admits many valid expansions, we pair BLEU \citep{papineni2002bleu} and ROUGE-L \citep{lin2004rouge} with full retention across the 329 validation prompts specifying a color, count, or position: DRAFT keeps all checked words in 80.5\% of prompts, close to the 78.1\% rate for the references, which often paraphrase prompt words.
Retention varies by attribute. DRAFT retains 97.0\% of color words but only 66.4\% of position words (\cref{tab:i2}).

\paragraph{Where the gap lies.}
\label{sec:e2e}
On GenEval, DRAFT often renders a single object correctly (95.94\% vs.\ 99.38\% for MiniT2I-L/16). Placing one object relative to another is harder (28.25\% vs.\ 84.50\% on Position, \cref{tab:e1}).
Position contributes 9.38 of the 21.64 points separating the models, the largest share among the six equally weighted categories. So far, we have evaluated the descriptions and images separately.
We next ask how much the image depends on $D$ and whether the read-out can flag likely image failures before synthesis.

\subsection{RQ2: Practical value of a readable continuous description \texorpdfstring{$D$}{D}}
\label{sec:rq2}\enlargethispage{1.1\baselineskip}

\finding{Finding 2.}{At 100 text steps in standalone runs, DRAFT loses 23.57 GenEval points when we remove $D$ but only 1.80 when we replace it with its re-encoded read-out. The text therefore preserves much of the description's value for synthesis. This dual representation supports three uses: (i)~pre-generation auditing to flag likely failures, (ii)~text-based editing to steer the image while keeping the prompt fixed, and (iii)~continuous interpolation to vary the rendering of the same subject.}

All experiments in this section fix the 400k weights of base DRAFT.

\begin{table}[t]
	\centering
	\caption{\textbf{Image condition ablation} (DRAFT, 400k). The first three rows hold the prompt $P$ fixed and vary the description input in the $D$ slot; the last row masks the original prompt $P$ (\appref{app:control}{tab:f1}).}
	\label{tab:slot}
	\small
	\setlength{\tabcolsep}{4pt}
	\begin{tabular*}{\linewidth}{@{\extracolsep{\fill}\hskip 24pt}l c c@{\hskip 24pt}}
		\toprule
		Image condition & GenEval \up & DPG-Bench \up \\
		\midrule
		Continuous $D$ (default) & 64.46 & 81.87 \\
		Text interface (re-encoded) & 62.66 & 82.36 \\
		Empty $D$ slot & 40.89 & 79.15 \\
		\midrule
		$D$ only ($P$ masked) & 61.47 & 79.54 \\
		\bottomrule
	\end{tabular*}
\end{table}

\paragraph{What does $D$ contribute beyond the prompt?}
\label{sec:slot}
On GenEval, DRAFT relies more on the sampled description than on the direct prompt input to the image branch. With $D$ still sampled from $P$, masking $P$ at the image stage costs 2.99 points. Keeping $P$ but zeroing and masking $D$ costs 23.57 points (\cref{tab:slot,tab:f1}, examples in \appref{app:rq2}{fig:verdictcases}).
Removing $D$ hurts object composition and color binding most, with two-object accuracy falling from 74.75\% to 29.80\% and color attribution from 49.00\% to 15.00\%. On dense DPG-Bench prompts, the two inputs complement each other. Using both improves the score by 2.72 points over $P$ alone and 2.33 over $D$ alone.

Removing $D$ also introduces a condition unseen during training, since DRAFT never trains with $P$ alone. To test whether the content of $D$ directly steers image generation when both inputs are present, we vary $D$ while keeping $P$ and image noise fixed. Across 100 controlled minimal-prompt pairs where color, material, lighting, weather, or background is specified solely in $D$, 100-step DRAFT achieves 100.0\% pairwise CLIP directional accuracy. The content of $D$ can therefore steer details that $P$ leaves open (Appendix~\ref{app:draftr_rq2}).

\paragraph{Can the read-out replace continuous $D$?}
\label{sec:interfaces}
At 100 text steps, replacing continuous $D$ with its re-encoded read-out changes the mean score by $-1.80$ points on GenEval and $+0.49$ on DPG-Bench across standalone runs (\appref{app:control}{tab:f1}). Decoding and re-encoding add 0.06\,s per image (\appref{app:timing}{tab:q1}). Users can thus switch to an editable text condition at little cost in time or average prompt following. The two interfaces diverge at one text step, where re-encoding improves GenEval by 10.83 points on a 240-prompt subset (\appref{app:control}{tab:o1}). Appendix~\ref{app:roundtrip} reports the sequence-level exact match rate (58.09\% for 100-step DRAFT) after a round trip.

\newlength{\rqtile}
\newcommand{\interprow}[2]{%
	\includegraphics[width=\linewidth]{figures/interp/#1_#2_a000.jpg} & \includegraphics[width=\linewidth]{figures/interp/#1_#2_a025.jpg} &
	\includegraphics[width=\linewidth]{figures/interp/#1_#2_a050.jpg} & \includegraphics[width=\linewidth]{figures/interp/#1_#2_a075.jpg} &
	\includegraphics[width=\linewidth]{figures/interp/#1_#2_a100.jpg}}
\begin{figure}[t]
	\centering
	\setlength{\rqtile}{\dimexpr(\textwidth-28.4pt)/8\relax}
	\begin{subfigure}[b]{\dimexpr 3\rqtile+5pt\relax}
		\centering
		\setlength{\tabcolsep}{1.2pt}\renewcommand{\arraystretch}{0.7}
		\begin{tabular}{@{}*{3}{>{\centering\arraybackslash}m{\rqtile}}@{}}
			\scriptsize\strut unedited & \scriptsize\strut bird $\rightarrow$ squirrel & \scriptsize\strut bird $\rightarrow$ owl \\[2pt]
			\includegraphics[width=\linewidth]{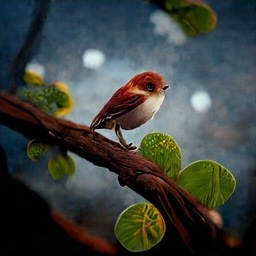} & \includegraphics[width=\linewidth]{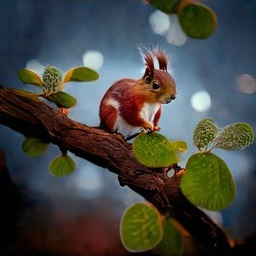} & \includegraphics[width=\linewidth]{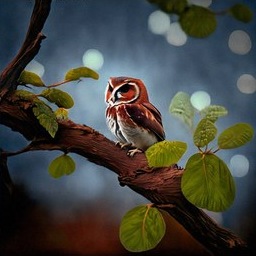} \\
			\includegraphics[width=\linewidth]{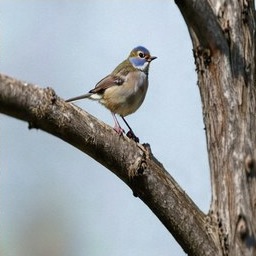} & \includegraphics[width=\linewidth]{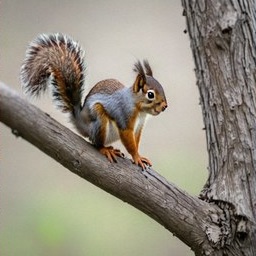} & \includegraphics[width=\linewidth]{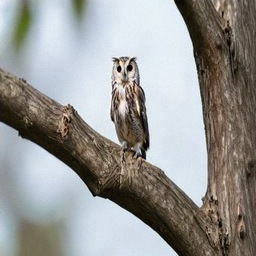}
		\end{tabular}
		\caption{Editing the read-out}
		\label{fig:editmain}
	\end{subfigure}\hfill
	\begin{subfigure}[b]{\dimexpr 5\rqtile+10pt\relax}
		\centering
		\setlength{\tabcolsep}{1.2pt}\renewcommand{\arraystretch}{0.7}
		\begin{tabular}{@{}*{5}{>{\centering\arraybackslash}m{\rqtile}}@{}}
			\scriptsize\strut$\alpha = 0$ & \scriptsize\strut$\alpha = 0.25$ & \scriptsize\strut$\alpha = 0.5$ & \scriptsize\strut$\alpha = 0.75$ & \scriptsize\strut$\alpha = 1$ \\[2pt]
			\interprow{DRAFT}{p01} \\
			\interprow{DRAFT}{p04}
		\end{tabular}
		\caption{Linear interpolation along continuous $D$}
		\label{fig:interp}
	\end{subfigure}
	\caption{\textbf{Editing and interpolating the continuous description $D$} (DRAFT). \emph{(a)} ``A small bird standing on a tree branch'': occurrences of the subject word in the read-out are replaced and the text is re-encoded into the $D$ slot with the original prompt and image noise fixed; rows are two seeds (\appref{app:edit}{fig:edit}). \emph{(b)} Linear interpolation between two sampled descriptions $D$ with prompt and image noise fixed; top: a diver in a yellow suit in an underwater library; bottom: a paper-cut red fox crossing a bridge (\appref{app:interp}{fig:interpall}).}
	\label{fig:readout}
\end{figure}

\paragraph{(i)~Pre-generation auditing.}
\label{sec:audit}
A missing term flags a higher risk of failing GenEval for either interface. Across 2,212 seed-matched GenEval samples, 10.8\% of read-outs omit a checked object, count, color, or position term. In this group, 28.9\% of images pass with continuous $D$ and 29.7\% with the re-encoded text. Both pass rates reach 65.6\% when all terms are present (\appref{app:audit}{tab:f3}). For continuous $D$, the check catches only about one in five failures. Even when every checked term is present, only 23.8\% of images generated from continuous $D$ pass the Position test. The read-out can flag omissions before synthesis but cannot verify the layout.

\paragraph{(ii)~Text-based editing.}
\label{sec:edit}
Editing the read-out and re-encoding it into the $D$ slot steers generation even with the original prompt $P$ and image noise fixed.
For example, replacing ``bird'' with ``squirrel'' or ``owl'' shifts the subject across seeds (\cref{fig:editmain}). In a human evaluation of 60 edits on 15 non-benchmark prompts (two edits and two seeds each), 33 of 58 decidable cases take full effect, 12 partial effect, and 13 none, with only one of six count edits fully successful (\appref{app:edit}{tab:g1,fig:edit}).

Read-out edits change the target less often but better preserve the original image when both methods succeed. Across the 60 pairs, CLIP favors the target more often when editing $P$ directly (93.3\%) than when editing $D$ (88.3\%, Appendix~\ref{app:draftr_rq2}). On the 52 pairs where both edits succeed by this criterion, whole-image similarity favors editing $D$ (0.907 vs.\ 0.839 CLIP image similarity; 0.138 vs.\ 0.240 normalized pixel L1).

\paragraph{(iii)~Continuous interpolation.}
\label{sec:interp}
Under linear interpolation $D_\alpha = (1-\alpha)D^{(1)} + \alpha D^{(2)}$ with fixed prompt and image noise, across four prompts intermediate images retained the main subject, so varying $D$ lets us explore different renderings of the same subject. The transitions can be abrupt, with most of the visible change occurring in one step (\cref{fig:interp}; \appref{app:interp}{fig:interpall}). \Cref{fig:grid3} shows the effects of varying both text and image seeds.

Base DRAFT can use its sampled description to steer the image, but obtaining that description takes 100 text steps in the default setting.
Reducing the text sampler to eight steps lowers GenEval from 64.46 to 59.01.
During training, the image branch sees reference descriptions.
We therefore test whether training it on the model's own eight-step descriptions makes these faster samples more useful for synthesis.

\subsection{RQ3: Generation efficiency, image quality, and description-based control}
\label{sec:rq3}\vspace{-3pt}

\finding{Finding 3.}{\DR gains most at low text budgets. Its GenEval lead over DRAFT is 10.00 points at eight text steps and 0.96 at 100. At their respective defaults, eight-step \DR outperforms 100-step DRAFT on GenEval and DPG-Bench and cuts end-to-end latency by 32\%. In the RQ2 editing test, both models usually follow changes to the text read-out, though \DR does so less often.}

\vspace{-4pt}\paragraph{Setup.}
\label{sec:rq3main}\enlargethispage{1.2\baselineskip}

From 350k onward, \DR uses its own eight-step $D$ for image training in 35\% of updates (Route~5, \cref{sec:training}), akin to scheduled sampling \citep{bengio2015scheduled} and conditioning augmentation \citep{ho2022cascaded}. Inference uses the same eight steps (Appendix~\ref{app:whysteps}). With data, optimizer, and step count fixed, rollouts add 5.5\% to training cost (\appref{app:cost}{tab:cost}).

\begin{table}[H]
	\centering
	\vspace{-5pt}\caption{\textbf{Paired difference, \DR minus DRAFT, at 400k.} Top: default text steps; bottom: matched text steps. Differences use unrounded scores.}
	\label{tab:r2}
	\small
	\setlength{\tabcolsep}{4pt}
	\begin{tabular*}{\linewidth}{@{\extracolsep{\fill}}l c c c c@{}}
		\toprule
		Benchmark & Text steps (DRAFT / \DR) & DRAFT & \DR & $\Delta$ \\
		\midrule
		GenEval & 100 / 8 & 64.46 & 69.02 & \textbf{+4.56} \\
		DPG-Bench & 100 / 8 & 81.87 & 84.57 & \textbf{+2.70} \\
		\midrule
		GenEval & 8 / 8 & 59.01 & 69.02 & +10.00 \\
		GenEval & 100 / 100 & 64.46 & 65.42 & +0.96 \\
		\bottomrule
	\end{tabular*}
\end{table}

\begin{figure}[t]
	\centering
	\includegraphics[width=\textwidth]{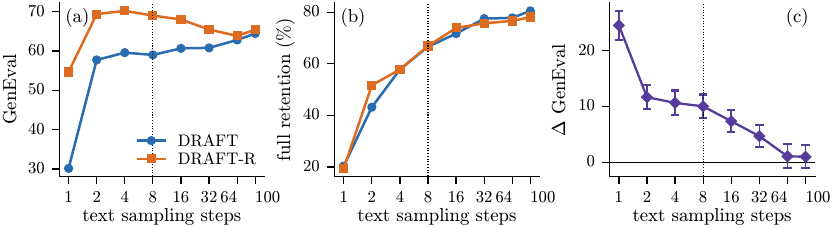}
	\caption{\textbf{Text sampling steps at 400k.} \emph{(a)} GenEval and \emph{(b)} the full-retention rate of the read-out against the number of text steps on a logarithmic axis. \emph{(c)} Paired GenEval difference $\Delta$, \DR minus DRAFT, at matched steps. The dotted line marks the 8 steps used to generate $D$ in the continuation of \DR. Exact values are in \appref{app:matched}{tab:steps}.}
	\label{fig:steps}
\end{figure}

\paragraph{Quality and efficiency gains.}
Under default settings, \DR outperforms 100-step DRAFT using only 8 text steps, gaining $+4.56$ points on GenEval and $+2.70$ on DPG-Bench (\cref{tab:r2}). Compared with DRAFT, \DR gains 2.59 points on GenAI-Bench. On TIIF-Bench, the gain is concentrated on short prompts (+3.51 vs.\ +0.01 on long prompts, \cref{tab:main}). On DPG-Bench, \DR trails MiniT2I-L/16 by 0.73 points and leads on attribute, relation, and global questions (\cref{tab:e2}).
All six GenEval categories improve, led by color attribution ($+8.75$) and two objects ($+8.08$; \cref{tab:e1}), and \DR stays ahead on GenEval and DPG-Bench across all five checkpoints after the 350k branch (\appref{app:traj}{fig:traj,tab:h1}).
Across 2 to 8 text steps, \DR scores 69.0--70.2 on GenEval, exceeding DRAFT at every step count (\cref{fig:steps}a, \cref{tab:steps}). Faster text sampling cuts latency from 18.87 to 12.82\,s on one A800, with image synthesis at 12.27\,s for both (\appref{app:rq3}{tab:q1}).

\paragraph{Matched-step behavior across text budgets.}
\label{sec:textsteps}\label{sec:rq3when}\label{sec:rq3where}
At matched text sampling budgets, \DR gains 10.00 GenEval points over DRAFT at eight steps and 0.96 points at 100 steps (\cref{tab:r2}; \cref{fig:steps}c), while full lexical retention at eight steps changes from 66.6\% to 66.9\% ($+0.30$ percentage points; \appref{app:matched}{tab:i5}). The difference in full retention at the two defaults (80.5\% vs.\ 66.9\%, \cref{tab:freetext}) thus nearly disappears when both models use eight steps.
Lexical retention alone would select the wrong sampling budget for \DR. From four to 100 text steps, full retention rises from 57.8\% to 78.1\% while GenEval falls from its peak of 70.22 to 65.42 (\cref{fig:steps}a,b).
\DR scores 3.60 points higher at eight steps than at 100. Training on eight-step rollouts in Route~5 may help the image branch adapt to descriptions generated in just a few steps. The comparison with DRAFT also reflects a higher share of $(P,D)$ updates (21.7\% to 45\%) and extra training time (Appendix~\ref{app:p3}).

\paragraph{Does the description still control the image?}
\label{sec:draftr_rq2}
At eight text steps, the continuous and re-encoded interfaces gave the same GenEval pass/fail verdict on 89.5\% of 2,212 matched image pairs (\appref{app:draftr_rq2}{tab:draftr_rq2}). In this paired run with matched image seeds (70.34 vs.\ 69.02 in \cref{tab:main}), removing $D$ costs 4.58 GenEval points, while re-encoding changes the score by $+0.67$. Both forms remain useful at eight steps.

We repeat the 60 editing trials from \cref{sec:edit} with \DR, changing the text read-out while keeping the original prompt and image noise fixed. Across all 60 trials, CLIP favors the edited target in most pairs for both models (61.7\% for \DR and 88.3\% for DRAFT).
In a separate test where the prompt leaves the detail open, both models follow $D$ in at least 98 of 100 pairs by the same criterion (Appendix~\ref{app:draftr_rq2}).

\subsection{How does the description source affect GenEval and spatial accuracy?}
\label{sec:extexp}

Despite the GenEval gains in RQ3, relative placement remains the largest source of the GenEval gap identified in \cref{sec:e2e}. For \DR, Position accounts for 9.0 of the 17.08 points separating it from MiniT2I-L/16 (30.50\% vs.\ 84.50\%, \cref{tab:e1}).
To measure how much of this gap the description alone can close, we hold the 400k \DR image weights and per-sample image seeds fixed and replace only the description fed into the $D$ slot (\cref{tab:extexp}; protocols and lexical checks in Appendices~\ref{app:draftr_rq2} and~\ref{app:timing}).

On overall GenEval, the built-in text flow scores within 0.11 points of two external prompt expanders. In this paired evaluation (\cref{tab:draftr_rq2}), the shared 956M model scores 70.34 with its own eight-step flow, compared with 70.31 for single-pass Qwen3.5-0.8B and 70.24 for single-pass Qwen2.5-1.5B-Instruct. Generating a description takes 0.56\,s including read-out, compared with 5.02 and 1.97\,s, respectively, and requires no extra parameters.

\begin{table}[H]
	\caption{\textbf{GenEval scores for different description sources with \DR image weights.} The built-in flow uses 8 text steps; built-in time includes text read-out. The 27B annotation teacher uses up to 4 rounds of lexical checks.}
	\label{tab:extexp}
	\centering
	\small
	\setlength{\tabcolsep}{4pt}
	\begin{tabular*}{\linewidth}{@{\extracolsep{\fill}}l c c c c c c@{}}
		\toprule
		Description source ($\rightarrow$ \DR) & Extra params & Text time (s) & Overall \up & Position & Color Attr & $\Delta$ vs.\ Built-in \\
		\midrule
		Empty $D$ slot (\texttt{no\_d}) & 0 & 0.00 & 65.77 & 28.50 & 53.75 & $-$4.58 \\
		Built-in 8-step continuous flow & 0 & 0.56 & 70.34 & 32.75 & 62.25 & Baseline \\
		Qwen3.5-0.8B (1-pass) & 0.8B & 5.02 & 70.31 & 40.00 & 51.25 & $-$0.03 \\
		Qwen2.5-1.5B-Instruct (1-pass) & 1.5B & 1.97 & 70.24 & 35.50 & 54.25 & $-$0.11 \\
		Qwen3-1.7B (1-pass) & 1.7B & 2.47 & 73.58 & 38.00 & 66.75 & +3.24 \\
		\midrule
		Qwen3.8-27B (teacher, $\le 4$ rds) & 27B & --- & 79.06 & 67.25 & 63.75 & +8.71 \\
		\bottomrule
	\end{tabular*}
\end{table}

The built-in text flow still limits spatial accuracy. The paired Position baseline is 32.75\%, versus 30.50\% in the standalone run (\cref{tab:e1}). With the image weights fixed, single-pass Qwen3-1.7B raises GenEval to 73.58 (Position 32.75\% to 38.00\%), and descriptions from the Qwen3.8-27B annotation teacher (\cref{sec:pdi}; up to four lexical-check rounds) lift GenEval to 79.06 ($+8.71$) while more than doubling Position from 32.75\% to 67.25\% (contributing 5.75 of the 8.71-point gain).
Single-pass Qwen3-1.7B and the 27B teacher both retain 100\% of checked prompt terms, yet differ by 29.25 percentage points on Position.
The lexical audit for \cref{tab:extexp} misses this difference in layout accuracy.

\section{Discussion and Limitations}
\label{sec:discussion}

\paragraph{Discussion.}
\label{sec:what}
Taken together, RQ1--RQ3 show that one shared backbone supports competitive dense-prompt synthesis and a consistent editable read-out, while exposing clear bottlenecks on short-prompt spatial layout and localized edits.
Missing terms can flag likely image failures (\cref{sec:audit}), but lexical retention captures only part of what makes a description useful for synthesis. In particular, GenEval can fall as full retention rises, and spatial accuracy can differ even at identical retention rates (\cref{fig:steps,sec:extexp}). When $P$ leaves a detail open, CLIP favors the attribute specified in $D$ in 98 of 100 pairs for \DR (Appendix~\ref{app:draftr_rq2}).

\paragraph{Limitations.}
\label{sec:limitations}\label{sec:future}
Compared with dedicated image-only generators such as MiniT2I-L/16, base DRAFT still trails on short-prompt spatial relations, exact counting, and visual text rendering (\cref{tab:e1,tab:e4}).
The built-in text flow remains a bottleneck for spatial accuracy. With the image weights fixed, replacing its descriptions with those from the annotation teacher raises Position accuracy from 32.75\% to 67.25\% (\cref{tab:extexp}).
In addition, online rollouts in \DR apply stop-gradient at a fixed step budget without end-to-end image feedback to the text flow, and our current training and evaluation are limited to $512\times 512$ resolution.
\section{Conclusion}
\label{sec:conclusion}

DRAFT shows that a pixel-space text-to-image flow model can generate a detailed description in the continuous space of a frozen text encoder, use it directly alongside the prompt for synthesis, and read it out as text in one parallel pass so that a user can inspect, edit, and re-encode it into the same conditioning slot.
\DR uses its own few-step descriptions for a portion of image training and improves prompt following with fewer text steps while preserving consistency between the continuous description and its re-encoded text.
When the prompt leaves details open, the description can steer them; when an edit contradicts an explicit prompt requirement, its influence can weaken.

\bibliographystyle{unsrtnat}
\addtolength{\bibsep}{-0.9pt}\bibliography{references}

\clearpage
\appendix
\section{Model, data, and training}
\label{app:setup}
\begingroup
\setlength{\intextsep}{6pt plus 2pt minus 2pt}
\captionsetup{skip=4pt}

\subsection{Model and training objectives}
\label{app:impl}

\begin{table}[H]
	\caption{\textbf{Training routes, forward modes, and supervision targets.} All GPUs use the same route per step. Route~5 samples $D$ with eight gradient-free \texttt{TEXT\_FLOW} steps at CFG~2 before the image update.}
	\label{tab:routes}
	\centering
	\small
	\setlength{\tabcolsep}{3.5pt}
	\begin{tabularx}{\textwidth}{@{}c l L{2.6cm} L{3.0cm} Y c@{}}
		\toprule
		Route & Mode for loss & Condition & Noisy input & Selected head and output & Loss \\
		\midrule
		1 & \texttt{TEXT\_FLOW} & $P$ & $\widetilde D_t$ & Text-flow head, $\hat D_0$ & $\Ltxt$ \\
		2 & \texttt{TEXT\_DECODE} & $P$ & $D_{\mathrm{dec}}$ & Parallel decoding head (512 tok.) & $\Ldec$ \\
		3 & \texttt{IMAGE\_FLOW} & $D_0$, $P$ masked & noisy RGB & Image-flow head, clean RGB & $\Limg$ \\
		4 & \texttt{IMAGE\_FLOW} & $P$, $D_0$ & noisy RGB & Image-flow head, clean RGB & $\Limg$ \\
		5 & \texttt{IMAGE\_FLOW} & $P$, sampled $D$ & noisy RGB & Image-flow head, clean RGB & $\Limg$ \\
		\bottomrule
	\end{tabularx}
\end{table}

\begin{table}[H]
	\caption{\textbf{DRAFT architecture and optimizer.} The 956,436,736 trainable parameters exclude the frozen encoder.}
	\label{tab:arch}
	\centering
	\small
	\setlength{\tabcolsep}{5pt}
	\begin{tabularx}{\textwidth}{@{}l L{2.65cm} Y@{}}
		\toprule
		Group & Item & Setting \\
		\midrule
		Text encoder & Model & FLAN-T5-Large, frozen (341,231,104 params); encodes $P$ and reference $D_0$ offline \\
		 & Normalization & Shared per-channel mean and standard deviation across $P$ and $D$ \\
		\midrule
		Backbone & Patch \& width & $16\times16$ conv to 128 ch., linear to 1,280; 20 heads ($\text{dim}=64$); SwiGLU width 3,456 \\
		 & Normalization & RMSNorm with learned scale; per-head RMSNorm on queries and keys \\
		\midrule
		Heads & Text flow / decode & RMSNorm, linear $1{,}280\to1{,}024$; decode adds GELU, linear $1{,}024\to32{,}128$ \\
		 & Image flow & RMSNorm, linear $1{,}280\to768$, zero-initialized \\
		\midrule
		Optimization & Optimizer & AdamW ($\text{lr}=10^{-4}$, $\beta=(0.9,0.999)$, $\epsilon=10^{-8}$, weight decay 0.05, grad clip 1.0) \\
		 & Schedule \& batch & 5,000 linear warm-up then constant; $8\text{ GPUs}\times64\times2=1{,}024$; EMA decay 0.9999 \\
		 & Initialization & Xavier uniform for linear and convolution layers except the image head; control tokens $\mathcal{N}(0,0.02^2)$ \\
		\bottomrule
	\end{tabularx}
\end{table}

Only \texttt{TEXT\_FLOW} projects $[\widetilde D_t;\hat D_0]$ from 2,048 to 1,024 features per position (\cref{sec:structure}).

\subsection{Data construction}
\label{app:data}

\begin{table}[H]
	\caption{\textbf{The eight sources of DRAFT-PDI-full} (Prompt--Detail--Image counts; total 23,614,114). \textbf{Bold} marks fields produced in this work (``+'' includes the image); Stage is the training step range.}
	\label{tab:data}
	\centering
	\small
	\setlength{\tabcolsep}{4pt}
	\begin{tabularx}{\textwidth}{@{}L{4.95cm} r Y Y l@{}}
		\toprule
		Dataset & Size & Prompt source & Detail source & Stage \\
		\midrule
		CC12M \citep{changpinyo2021cc12m} & 10,968,539 & LLaVA short \citep{liu2023llava} & LLaVA long caption & 0--250k \\
		synthetic \citep{egan2024dalle3captions} & 1,194,805 & orig.\ short caption & long + image, \textbf{expanded} & 0--250k \\
		DALL$\cdot$E 3 Discord \citep{laion2023dalle3discord} & 17,433 & orig.\ caption & orig.\ synthetic caption & 0--250k \\
		FLUX-Reason-6M \citep{fang2025fluxreason} & 5,475,279 & orig.\ summary; 73.39\% \textbf{condensed} & orig.\ detail & all \\
		fine-t2i \citep{ma2026finet2i} & 1,702,452 & orig.\ field & orig.\ field & all \\
		JourneyDB \citep{sun2023journeydb} & 4,151,030 & orig.\ caption & caption + image, \textbf{expanded} & all \\
		BLIP3o-60k \citep{chen2025blip3o} & 58,859 & \textbf{condensed} & caption + image, \textbf{expanded} & all \\
		ShareGPT-4o \citep{chen2025sharegpt4o} & 45,717 & \textbf{condensed} & orig.\ prompt & all \\
		\midrule
		\textbf{Total} & \textbf{23,614,114} & & & \\
		\bottomrule
	\end{tabularx}
\end{table}

Qwen3.6-27B \citep{qwen2026qwen36} supplied missing fields for BLIP3o-60k and ShareGPT-4o. Qwen3.8-27B \citep{qwen2026qwen38} supplied them for synthetic, JourneyDB and FLUX-Reason-6M. We retained fields that passed the rule and InternVL3.5-38B checks in \cref{sec:pdi} \citep{wang2025internvl35}.
We tokenize without extra special tokens and pad with EOS. T5 masks padding in both slots. DRAFT masks only prompt padding and supervises trailing EOS tokens in $\Ldec$.

\begin{table}[H]
	\caption{\textbf{Length in T5 tokens by source} before truncation; Limit is reserved positions and Fit is the percentage within Limit.}
	\label{tab:lengths}
	\centering
	\vspace{3pt}
	\small
	\setlength{\tabcolsep}{3.6pt}
	\begin{tabular*}{\linewidth}{@{\extracolsep{\fill}}l *{14}{c}@{}}
		\toprule
		 & \multicolumn{7}{c}{Prompt length} & \multicolumn{7}{c}{Detail length} \\
		\cmidrule(lr){2-8}\cmidrule(l){9-15}
		Dataset & P50 & P90 & P95 & P99 & P99.5 & Limit & Fit (\%) & P50 & P90 & P95 & P99 & P99.5 & Limit & Fit (\%) \\
		\midrule
		CC12M & 34 & 43 & 45 & 51 & 53 & 128 & $>$99.99 & 99 & 163 & 187 & 256 & 284 & 512 & 99.99 \\
		DALL$\cdot$E 3 Discord & 71 & 140 & 162 & 223 & 247 & 128 & 85.66 & 249 & 344 & 373 & 432 & 467 & 512 & 99.70 \\
		synthetic & 42 & 58 & 64 & 78 & 84 & 128 & 99.99 & 453 & 473 & 478 & 488 & 492 & 512 & 99.99 \\
		BLIP3o-60k & 18 & 31 & 36 & 44 & 47 & 128 & 100 & 270 & 304 & 315 & 338 & 348 & 512 & 100 \\
		ShareGPT-4o & 33 & 46 & 49 & 56 & 58 & 128 & 100 & 86 & 249 & 392 & 473 & 496 & 512 & 99.70 \\
		JourneyDB & 31 & 67 & 85 & 129 & 152 & 128 & 98.98 & 453 & 472 & 478 & 488 & 491 & 512 & $>$99.99 \\
		FLUX-Reason-6M & 52 & 63 & 66 & 75 & 79 & 128 & $>$99.99 & 241 & 286 & 301 & 331 & 344 & 512 & 99.99 \\
		fine-t2i & 36 & 68 & 82 & 118 & 132 & 128 & 99.41 & 239 & 293 & 312 & 350 & 365 & 512 & $>$99.99 \\
		\midrule
		All sources & & & & & & 128 & 99.77 & & & & & & 512 & 99.99 \\
		\bottomrule
	\end{tabular*}
\end{table}

\paragraph{Annotation instructions and release.}
\label{app:prompts}\label{app:release}
For synthetic and JourneyDB, we request one paragraph grounded in the image and caption (360--400 tokens, target 390). For FLUX-Reason-6M, we condense the caption into 1--3 sentences (30--45 words). \Cref{tab:lengths} reports lengths after T5 tokenization, before truncation.
Where permitted, we release sample IDs and newly generated text. The original sources distribute the images.

\subsection{Training cost and modality exposure}
\label{app:cost}

Training times exclude validation and checkpointing. Expected exposures equal the sum over stages of steps $\times$ 1,024 examples $\times$ route probability. Route~5 reallocates image updates to sampled descriptions while the two text routes retain the same budgets.

\begin{table}[H]
	\caption{\textbf{Training cost} (GPU$\cdot$h sums 8 GPUs; 400k totals include the shared 0--350k steps).}
	\label{tab:cost}
	\centering
	\vspace{3pt}
	\small
	\setlength{\tabcolsep}{4pt}
	\begin{tabular*}{\linewidth}{@{\extracolsep{\fill}}l c c c c@{}}
			\toprule
			Training segment & Steps & Training time & GPU$\cdot$h & Median step time \\
			\midrule
			0--250k & 250k & 133.98 h & 1071.8 & 1.48 s \\
			250k--350k & 100k & 55.62 h & 445.0 & 1.61 s \\
			350k--400k, DRAFT (ours) & 50k & 29.09 h & 232.7 & 1.77 s \\
			350k--400k, DRAFT-R (ours) & 50k & 41.12 h & 329.0 & 2.44 s \\
			\midrule
			Total: DRAFT (ours), 0--400k & 400k & 218.69 h & 1749.5 & --- \\
			Total: DRAFT-R (ours), 0--350k plus continuation & 400k & 230.72 h & 1845.8 & --- \\
			\bottomrule
		\end{tabular*}
\end{table}

\begin{table}[H]
	\caption{\textbf{Sample exposures over 400k steps.} Percentages use all updates. The last two columns are nested subsets of image updates. Counts are rounded independently. $^{a}$256M pretraining and 41M fine-tuning examples \citep{wang2026minit2i}.}
	\label{tab:exposure}
	\centering
	\vspace{3pt}
	\small
	\setlength{\tabcolsep}{4pt}
	\begin{tabular*}{\linewidth}{@{\extracolsep{\fill}}l c c c c c@{}}
		\toprule
		& & & & \multicolumn{2}{c}{Of the image updates} \\
		\cmidrule(l){5-6}
		Model & Total & Text updates & Image updates & condition $P$ + $D$ & $D$ generated \\
		\midrule
		MiniT2I-L/16 & 297M & 0 & 297M$^{a}$ & n/a (single caption) & n/a \\
		DRAFT (ours) & 409.6M & 143M (35\%) & 266M (65\%) & 89M (21.7\%) & 0 \\
		\DR (ours) & 409.6M & 143M (35\%) & 266M (65\%) & 101M (24.6\%) & 18M (4.4\%) \\
		\midrule
		\addlinespace[3pt]
		\multicolumn{6}{@{}l@{}}{\textbf{Expected exposures by route}} \\
		\addlinespace[2pt]
		Model & 1: Text flow & 2: Decode & 3: $D_0$ & 4: $P+D_0$ & 5: $P+D$ \\
\midrule
DRAFT & 115M & 29M & 177M & 89M & 0 \\
\DR & 115M & 29M & 166M & 83M & 18M \\
\bottomrule
\end{tabular*}
\end{table}

\endgroup

\clearpage
\section{Evaluation protocol}
\label{app:protocol}

SD3-Medium appears only in \cref{fig:gallery}. PixelFlow uses $1{,}024\times1{,}024$ in that gallery and $512\times512$ for local benchmark runs.

\begin{table}[H]
	\caption{\textbf{Models and sampling settings.} For DRAFT and \DR, we evaluate the EMA weights of the 400k checkpoints with 100 Euler image steps by default. CFG denotes classifier-free guidance \citep{ho2022cfg}.}
	\label{tab:protocol}
	\centering
	\small
	\setlength{\tabcolsep}{4pt}
	\begin{tabular*}{\linewidth}{@{\extracolsep{\fill}}l l l l l@{}}
		\toprule
		Model & Weights & Resolution & Text steps / CFG & Image steps / CFG \\
		\midrule
		DRAFT (ours) & this work, 400k & $512 \times 512$ & 100 / 2 & 100 / 6 \\
		\DR (ours) & this work, 400k & $512 \times 512$ & 8 / 2 & 100 / 6 \\
		MiniT2I-L/16 \citep{wang2026minit2i} & official public weights & $512 \times 512$ & --- & 100 / 6 \\
		PixelFlow-XL/4 \citep{chen2025pixelflow} & public weights & $512 \times 512$ & --- & 4 stages $\times$ 10 / 4 \\
		PixNerd-XXL/16 \citep{wang2025pixnerd} & public weights & $512 \times 512$ & --- & 25 / 4 \\
		PixelGen-XXL/16 \citep{ma2026pixelgen} & public weights & $512 \times 512$ & --- & 25 / 4 \\
		DeCo-XXL/16 \citep{ma2025deco} & public weights & $512 \times 512$ & --- & 25 / 4 \\
		SD3-Medium \citep{esser2024sd3} & public weights & $1{,}024 \times 1{,}024$ & --- & 28 / 7 \\
		\bottomrule
	\end{tabular*}
\end{table}

\paragraph{External pixel-space baselines.}
PixNerd, PixelGen and DeCo use the released Adam--LM sampler (JiT variant for PixelGen), time shift 3, solver order 2 and an empty negative prompt. PixelFlow uses the 1,024-scale \texttt{latent\_size} argument at 512 resolution. Daggers in \cref{tab:main} identify author-reported scores.
TIIF-Bench uses one image per prompt length for each of 277 items. All runs use Qwen2.5-VL-72B-Instruct-AWQ \citep{bai2025qwen25vl} with the same judge weights. Tensor parallelism varies by batch. The eight-step run fixes a seed per item for judge-template selection.

\paragraph{Paired comparisons.}
Paired runs match prompts and, where applicable, seeds. Each recipe has one training trajectory.

\section{RQ1: End-to-end generation quality}
\label{app:rq1}

\subsection{Image benchmarks}
\label{app:bench}

\begin{table}[H]
	\caption{\textbf{GenEval by category for the models of \cref{tab:main}.} Both DRAFT models use their default configurations. PixelGen and DeCo are scored locally with the same GenEval script. $^{\dagger}$ marks a model whose scores are quoted directly as rounded by its authors, converted to the 0--100 scale (including PixNerd-XXL/16, whose six rounded categories average 72.33 vs.\ reported 73.00); a dash marks a category that the authors do not report. Parameters exclude the text encoder.}
	\label{tab:e1}
	\centering
	\small
	\setlength{\tabcolsep}{4pt}
	\begin{tabular*}{\linewidth}{@{\extracolsep{\fill}}l c c c c c c c c@{}}
		\toprule
		Model & Params & Overall & Position & Colors & Color attr. & Counting & Two obj. & Single obj. \\
		\midrule
		PixelFlow-XL/4$^{\dagger}$ & 882M & 60.00 & --- & --- & --- & --- & --- & --- \\
		PixNerd-XXL/16$^{\dagger}$ & 1.2B & 73.00 & 71.00 & 83.00 & 53.00 & 44.00 & 86.00 & 97.00 \\
		PixelGen-XXL/16 & 1.1B & 80.63 & 75.75 & 91.76 & 69.00 & 58.44 & 89.14 & 99.69 \\
		DeCo-XXL/16 & 1.1B & 83.09 & 72.50 & 91.49 & 75.75 & 66.25 & 93.18 & 99.38 \\
		MiniT2I-L/16 & 912M & 86.10 & 84.50 & 93.09 & 71.25 & 74.69 & 93.69 & 99.38 \\
		\midrule
		DRAFT (ours) & 956M & 64.46 & 28.25 & 85.37 & 49.00 & 53.44 & 74.75 & 95.94 \\
		\DR (ours) & 956M & 69.02 & 30.50 & 88.03 & 57.75 & 58.13 & 82.83 & 96.88 \\
		\bottomrule
	\end{tabular*}
\end{table}

MiniT2I-L/16 leads DRAFT by 21.64 GenEval points and \DR by 17.08. Position alone accounts for 9.0 points of the latter gap. Differences in training data, image exposure and fine-tuning (\cref{tab:exposure}) prevent attributing the gap to parameter sharing alone.

\begin{table}[H]
	\caption{\textbf{DPG-Bench by question type.} Both DRAFT models use their default configurations. $^{\dagger}$ marks a model whose scores are reported by its authors \citep{chen2025pixelflow,wang2025pixnerd,ma2025deco}; a dash marks a breakdown that the authors do not report. \textbf{Bold} and \underline{underline} mark the best and the second-best score of each column.}
	\label{tab:e2}
	\centering
	\small
	\setlength{\tabcolsep}{4pt}
	\begin{tabular*}{\linewidth}{@{\extracolsep{\fill}}l c c c c c c@{}}
		\toprule
		Model & Attribute & Entity & Relation & Global & Other & Overall \\
		\midrule
		PixelFlow-XL/4$^{\dagger}$ & --- & --- & --- & --- & --- & 77.93 \\
		PixNerd-XXL/16$^{\dagger}$ & 87.20 & 87.90 & 91.30 & 80.50 & 72.80 & 80.90 \\
		PixelGen-XXL/16 & 86.85 & 88.48 & 92.79 & 78.42 & 69.20 & 79.69 \\
		DeCo-XXL/16$^{\dagger}$ & --- & --- & --- & --- & --- & 81.40 \\
		MiniT2I-L/16 & \underline{88.01} & \textbf{91.40} & \underline{93.44} & \underline{81.46} & \textbf{86.80} & \textbf{85.30} \\
		\midrule
		DRAFT (ours) & 86.61 & 88.66 & 93.33 & 78.72 & \underline{82.40} & 81.87 \\
		\DR (ours) & \textbf{88.59} & \underline{90.66} & \textbf{94.37} & \textbf{83.28} & 81.20 & \underline{84.57} \\
		\bottomrule
	\end{tabular*}
\end{table}

\begin{table}[H]
	\caption{\textbf{TIIF-Bench testmini} (277 items, short S and long L prompts, scores $\times 100$, shared Qwen judge weights). DRAFT uses 100 text steps and \DR uses 8. \textbf{Bold} and \underline{underline} mark the top two distinct scores per row and prompt length at displayed precision. The nine-way mean weights three Basic rows, five Advanced sub-attributes and Real-world overall equally. $^{a}$\,Mean over 26 categories (eight per combination, one each for Text Generation and Style Control). $^{b}$\,Unweighted mean of the three Basic rows (official Basic overall). $^{c}$\,Unweighted mean of the five Advanced sub-attributes.}
	\label{tab:e4}
	\centering
	\footnotesize
	\setlength{\tabcolsep}{2.3pt}
	\begin{tabular*}{\linewidth}{@{\extracolsep{\fill}}l *{14}{c}@{}}
		\toprule
		 & \multicolumn{2}{c}{\shortstack{PixelFlow\\-XL/4}} & \multicolumn{2}{c}{\shortstack{PixNerd\\-XXL/16}} & \multicolumn{2}{c}{\shortstack{PixelGen\\-XXL/16}} & \multicolumn{2}{c}{\shortstack{DeCo\\-XXL/16}} & \multicolumn{2}{c}{\shortstack{MiniT2I\\-L/16}} & \multicolumn{2}{c}{\shortstack{DRAFT\\(ours)}} & \multicolumn{2}{c}{\shortstack{\DR\\(ours)}} \\
		\cmidrule(lr){2-3}\cmidrule(lr){4-5}\cmidrule(lr){6-7}\cmidrule(lr){8-9}\cmidrule(lr){10-11}\cmidrule(lr){12-13}\cmidrule(lr){14-15}
		Dimension & S & L & S & L & S & L & S & L & S & L & S & L & S & L \\
		\midrule
		Basic: Attribute & 49.00 & 51.50 & 69.00 & 66.50 & 70.00 & 66.50 & 78.00 & 72.50 & \underline{79.00} & \underline{73.50} & 67.00 & 71.00 & \textbf{80.00} & \textbf{76.50} \\
		Basic: Relation & 62.50 & 63.32 & 72.46 & 79.30 & 72.86 & 72.76 & \underline{80.74} & 75.88 & \textbf{83.20} & \underline{79.54} & 77.86 & \textbf{80.29} & 73.69 & 73.69 \\
		Basic: Reasoning & 51.58 & 52.54 & \underline{74.60} & 77.21 & 69.44 & \underline{77.69} & 74.08 & 74.69 & \textbf{75.12} & \textbf{79.29} & 71.17 & 75.21 & 70.56 & 73.17 \\
		Advanced: Following (overall)$^{a}$ & 48.20 & 47.67 & 62.39 & 61.26 & 53.41 & 61.02 & 57.34 & 59.44 & \underline{63.88} & \textbf{64.55} & 57.85 & \underline{64.01} & \textbf{64.35} & 62.52 \\
		Advanced: Attribute+Relation & 51.02 & 52.16 & 70.83 & 70.41 & 61.44 & 64.90 & 65.72 & 65.27 & \underline{71.06} & 71.36 & 63.45 & \textbf{73.75} & \textbf{73.40} & \underline{72.49} \\
		Advanced: Attribute+Reasoning & 52.53 & 46.84 & 57.95 & 61.15 & 54.97 & 61.10 & 57.55 & 62.52 & 60.93 & \textbf{64.92} & \underline{62.27} & \underline{64.41} & \textbf{64.87} & 61.40 \\
		Advanced: Relation+Reasoning & 44.16 & 46.78 & \textbf{66.46} & 60.55 & 49.85 & \textbf{63.51} & 53.71 & 58.33 & \underline{62.86} & 60.95 & 53.23 & \underline{61.57} & 60.94 & 60.12 \\
		Advanced: Text Generation & 4.98 & 3.17 & 3.62 & 2.71 & 1.81 & 0.45 & 1.81 & 3.17 & \underline{25.34} & \textbf{27.15} & 22.62 & 6.33 & \textbf{29.41} & \underline{6.79} \\
		Advanced: Style Control & 66.67 & \underline{70.00} & 56.67 & 53.33 & 56.67 & \underline{70.00} & \underline{73.33} & 53.33 & \textbf{76.67} & \textbf{73.33} & 50.00 & 60.00 & 50.00 & 66.67 \\
		Real-world (overall) & 59.33 & 58.96 & 67.54 & \underline{64.93} & 64.18 & 63.06 & 63.06 & 62.31 & \textbf{72.39} & \textbf{73.51} & \underline{68.28} & 58.21 & 64.55 & 60.07 \\
		\midrule
		Basic mean$^{b}$ & 54.36 & 55.79 & 72.02 & 74.34 & 70.77 & 72.32 & \underline{77.61} & 74.36 & \textbf{79.11} & \textbf{77.44} & 72.01 & \underline{75.50} & 74.75 & 74.45 \\
		Advanced mean$^{c}$ & 43.87 & 43.79 & 51.11 & 49.63 & 44.95 & 51.99 & 50.42 & 48.52 & \textbf{59.37} & \textbf{59.54} & 50.31 & 53.21 & \underline{55.72} & \underline{53.49} \\
		Mean of 9 sub-attributes & 49.09 & 49.48 & 59.90 & 59.56 & 55.69 & 60.00 & 60.89 & 58.67 & \textbf{67.40} & \textbf{67.06} & 59.54 & 61.20 & \underline{63.05} & \underline{61.21} \\
		\bottomrule
	\end{tabular*}
\end{table}

The TIIF-Bench gain from DRAFT to \DR is concentrated on short prompts ($+3.51$ points vs.\ $+0.01$ on long prompts).

\clearpage
\paragraph{GenAI-Bench.}
\label{app:genai}
We compute VQAScore with CLIP-FlanT5-XXL in \texttt{t2v\_metrics} v3.0.

\begin{table}[H]
	\caption{\textbf{GenAI-Bench by prompt class and skill} (local VQAScore $\times 100$ on 1,600 prompts; 722 Basic and 871 Advanced plus 7 untagged prompts). Skill rows overlap due to multiple tags; \textbf{bold} and \underline{underline} mark best and second-best. Bottom rows report CLIPScore ($\times 100$) and LAION Aesthetic v2 on the same 1,600 images.}
	\label{tab:n1}
	\centering
	\small
	\setlength{\tabcolsep}{2.6pt}
	\begin{tabular*}{\linewidth}{@{\extracolsep{\fill}}l l c c c c c c c c@{}}
		\toprule
		Group & Subset & Prompts & \shortstack{PixelFlow\\-XL/4} & \shortstack{PixNerd\\-XXL/16} & \shortstack{PixelGen\\-XXL/16} & \shortstack{DeCo\\-XXL/16} & \shortstack{MiniT2I\\-L/16} & \shortstack{DRAFT\\(ours)} & \shortstack{\DR\\(ours)} \\
		\midrule
		Prompt class & Overall & 1,600 & 58.52 & 71.17 & 68.38 & 69.42 & \textbf{78.27} & 72.73 & \underline{75.32}\\
		 & Basic & 722 & 71.28 & 81.48 & 78.29 & 80.07 & \textbf{90.50} & 84.50 & \underline{88.07}\\
		 & Advanced & 871 & 47.88 & 62.58 & 60.05 & 60.53 & \textbf{68.11} & 63.09 & \underline{64.81}\\
		\midrule
		Basic skill & Attribute & 553 & 71.56 & 81.46 & 78.02 & 79.56 & \textbf{90.21} & 84.65 & \underline{87.95}\\
		Basic skill & Scene & 360 & 76.02 & 85.46 & 82.58 & 83.89 & \textbf{91.83} & 87.38 & \underline{89.48}\\
		Basic skill & Spatial relation & 386 & 71.25 & 82.90 & 80.73 & 82.73 & \textbf{90.65} & 85.05 & \underline{89.09}\\
		Basic skill & Action relation & 467 & 70.34 & 83.28 & 80.89 & 83.03 & \textbf{90.04} & 84.09 & \underline{88.44}\\
		Basic skill & Part relation & 195 & 67.60 & 78.85 & 75.57 & 77.51 & \textbf{90.81} & 84.49 & \underline{90.33}\\
		\midrule
		Advanced skill & Counting & 340 & 47.10 & 71.22 & 69.93 & 69.57 & \textbf{79.38} & 72.60 & \underline{74.19}\\
		Advanced skill & Comparison & 162 & 53.31 & 74.20 & 70.10 & 72.22 & \textbf{77.49} & 74.66 & \underline{74.75}\\
		Advanced skill & Differentiation & 296 & 50.89 & 74.50 & 72.40 & 72.51 & \textbf{80.91} & 74.34 & \underline{78.05}\\
		Advanced skill & Negation & 347 & 39.63 & 43.43 & 42.12 & 41.62 & \textbf{46.69} & 43.73 & \underline{44.77}\\
		Advanced skill & Universal & 147 & 53.57 & 69.83 & 66.37 & 69.03 & \textbf{73.21} & 71.15 & \underline{71.89}\\
		\midrule
		Alignment \& quality & CLIPScore ($\times 100$) & 1,600 & 25.78 & 27.75 & 27.24 & 27.87 & \textbf{29.41} & 27.94 & \underline{28.54}\\
		 & LAION Aesthetic v2 & 1,600 & 6.08 & 6.22 & \underline{6.60} & 6.32 & \textbf{6.71} & 6.51 & 6.53\\
		\bottomrule
	\end{tabular*}
\end{table}

\subsection{Freely generated descriptions}
\label{app:readouts}

Of the 512 prompts, 329 contain at least one checked color, count or position term.

\begin{table}[H]
	\caption{\textbf{Full free-text metrics} on 512 prompts (sacreBLEU \citep{papineni2002bleu,post2018sacrebleu}, ROUGE F1 \citep{lin2004rouge}, distinct-$n$ \citep{li2016distinct}, T5 tokens). ELF-B \citep{hu2026elf} reports translation and summarization scores on separate datasets.}
	\label{tab:i1}
	\centering
	\footnotesize
	\setlength{\tabcolsep}{2.6pt}
	\renewcommand{\arraystretch}{1.10}
	\resizebox{\textwidth}{!}{%
	\begin{tabular}{@{}l c l c c c c c c c c@{}}
		\toprule
		Model & Text steps & Task & BLEU \up & R-1 \up & R-2 \up & R-L \up & Adj. repeat \down & Dist-1 \up & Dist-2 \up & Mean length \\
		\midrule
		DRAFT (ours) & 16 & prompt $\rightarrow$ Detail & 8.73 & 50.69 & 14.39 & 25.09 & 0.23\% & 0.0485 & 0.3445 & 311.0 \\
		DRAFT-R (ours) & 16 & prompt $\rightarrow$ Detail & 9.15 & 51.07 & 14.66 & 25.14 & 0.22\% & 0.0457 & 0.3365 & 324.4 \\
		DRAFT (ours) & 100 & prompt $\rightarrow$ Detail & 10.41 & 52.15 & 16.43 & 26.35 & 0.12\% & 0.0436 & 0.3051 & 312.5 \\
		DRAFT-R (ours) & 100 & prompt $\rightarrow$ Detail & 10.50 & 52.65 & 16.56 & 26.44 & 0.10\% & 0.0411 & 0.2959 & 329.5 \\
		DRAFT-R (ours, default) & 8 & prompt $\rightarrow$ Detail & 8.42 & 50.20 & 14.00 & 24.69 & 0.33\% & 0.0474 & 0.3520 & 324.0 \\
		\midrule
		ELF-B (reported) & --- & WMT14 De--En translation & 26.4 & --- & --- & --- & --- & --- & --- & --- \\
		ELF-B (reported) & --- & XSum summarization & --- & 36.0 & 12.2 & 27.8 & --- & --- & --- & --- \\
		\bottomrule
	\end{tabular}}
\end{table}

\begin{table}[H]
	\caption{\textbf{Prompt-element retention} across 512 validation prompts (329 with checked elements: 562 color, 101 count, 137 position).}
	\label{tab:i2}
	\centering
	\footnotesize
	\setlength{\tabcolsep}{3pt}
	\begin{tabular*}{\linewidth}{@{\extracolsep{\fill}}l c c c c c@{}}
			\toprule
			Text & Color words \up & Count words \up & Position words \up & \shortstack{Content words\\(per-prompt mean) \up} & \shortstack{All checked\\terms retained \up} \\
			\midrule
			reference text (count) & 96.6\% (562) & 84.2\% (101) & 67.2\% (137) & 64.1\% (512 prompts) & 78.1\% (329 prompts) \\
			\midrule
			DRAFT, 100 text steps & 97.0\% & 89.1\% & 66.4\% & 71.4\% & 80.5\% \\
			DRAFT-R, 8 text steps (default) & 91.3\% & 74.3\% & 56.2\% & 63.1\% & 66.9\% \\
			DRAFT-R, 100 text steps & 96.6\% & 86.1\% & 63.5\% & 70.1\% & 78.1\% \\
			\bottomrule
		\end{tabular*}
\end{table}

\begin{figure}[H]
	\centering
	\footnotesize
	\captionsetup{skip=4pt}
	\setlength{\tabcolsep}{4pt}
	\setlength{\aboverulesep}{2pt}
	\setlength{\belowrulesep}{2pt}
	\setlength{\emergencystretch}{1.5em}
	\newcommand{\rcase}[2][2.85cm]{\raisebox{\dimexpr-\height+0.75\baselineskip\relax}{\includegraphics[width=#1,height=#1]{figures/rollouts/#2.png}}}
	\begin{tabularx}{\textwidth}{@{}c Y@{}}
		\toprule
		Generated $I$ ($P{+}D$) & Rollout details: Prompt $P$ and full parallel read-out $d$ of continuous $D$ \\
		\midrule
		\rcase{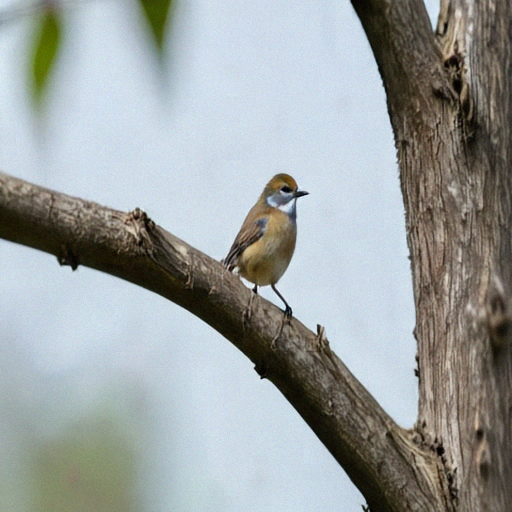} &
		\textbf{DRAFT} (100 text steps) \textbar\ Sample \texttt{object\_bird/seed1} (text seed 42001, image seed 42501)\par\vspace{1pt}
		\textbf{Prompt $P$:} ``a small bird standing on a tree branch''\par\vspace{1pt}
		\textbf{Read-out $d$ (full):} A small, delicate bird ispositioned centrally on a gnarled, slender tree branch that runs horizontally across the frame. The bird, facing slightly to the right, has its head turned in profile, displaying a vibrant mix of white plumage on its light-colored back, with a patch of reddish-brown on its chest and throat. Its eye is small, dark and beady-like, and its tiny, black feet grip the branch firmly. The tree branch itself is pronounced, characterized by rough, textured bark with dark browns crevices and subtle variations in tone, suggesting a dense natural structure. In the background, the environment is a soft-focus, atmospheric blur of dappled green and brown, hinting at a lush, out-of-focus foliage that creates a gentle, diffused light over the entire scene. This image presents a photography style. \\
		\midrule
		\rcase{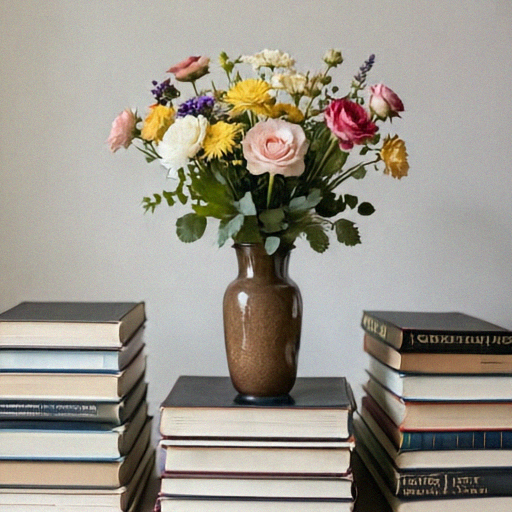} &
		\textbf{DRAFT} (100 text steps) \textbar\ Sample \texttt{position\_book\_vase/seed1} (text seed 42001, image seed 42501)\par\vspace{1pt}
		\textbf{Prompt $P$:} ``a vase of flowers on top of a stack of books''\par\vspace{1pt}
		\textbf{Read-out $d$ (full):} A delicate arrangement of flowers blooms centered on a simple vase resting upon a stack of books, creating a tranquil still life composition. The vase itself is dark green, possibly a rustic or woven ceramic, and holds a vibrant bouquet of flowers featuring a mix of soft pink roses, sunny yellow daisies, sprigs of white baby's breath, and sprigs of purple lavender, all complemented by lush foliage. This vase is placed atop a textured pile of books, which form a natural stand. The hardcovers are layered, their cover surfaces showing subtle variations in color, perhaps a shade from pale beige to black; the spines and titles are slightly subtly faded. The background consists of a warm, neutral-colored wall, softly out of focus, which enhances the depth and casts gentle shadows across the scene. This image presents a photography style. \\
		\midrule
		\rcase{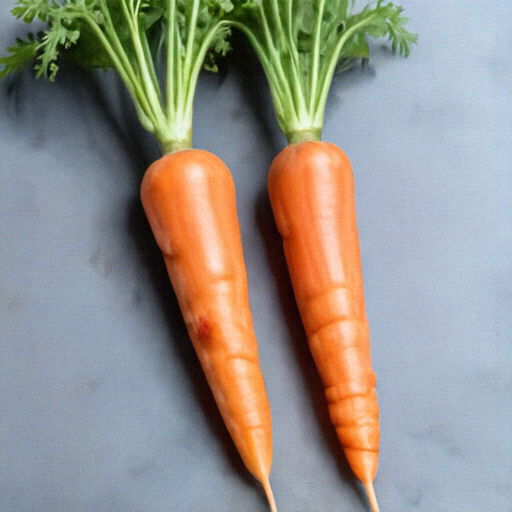} &
		\textbf{\DR} (8 text steps) \textbar\ Sample GenEval \texttt{00233/0} (text seed 2618845784552918581, image seed 4831609224232490116)\par\vspace{1pt}
		\textbf{Prompt $P$:} ``a photo of two carrots''\par\vspace{1pt}
		\textbf{Read-out $d$ (full):} A close view of two ripe carrots are positioned side-by-side against a neutral, light gray background. The carrots the top-hand carrots have a green, bumpy top adorned with subtle, branchings anda black speckled front that give their body. The stem is slender and tubular, contrasted by a widerer vibrant, straight stem. The deep red carrot is curled around the body, with the texture skin appearing smooth and slightly glossy near the tips. The leaves surrounding the carrots are small and slender, showing faint of fresh green, and their bases. conductive lines are visible through. The frame is a tightly filled composition that softly frames the subjects. The lighting is diffuse and even, creating minimal shadows and sharp highlights on the subjects, ensuring emphasis to define their form against the dark background. This image presents a still-life photography style. \\
		\midrule
		\rcase{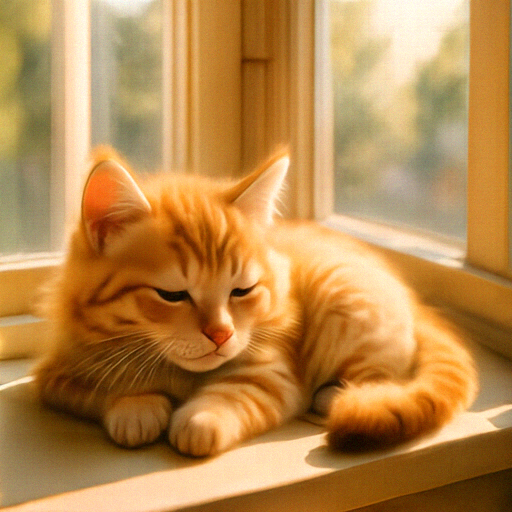} &
		\textbf{\DR} (8 text steps) \textbar\ Sample \texttt{sleeping\_kitten\_a/seed123456} (text seed 123456, image seed 123457; \cref{fig:teaser}, pos.~18)\par\vspace{1pt}
		\textbf{Prompt $P$:} ``A fluffy orange tabby kitten sleeping lazily on a sunlit wooden windowsill, warm afternoon sunlight, soft fur detail, shallow depth of field.''\par\vspace{1pt}
		\textbf{Read-out $d$ (full):} A fluffy, orange tabby kitten sits on the side in the foreground, body resting on a flat surface of a wide wooden windowsill that streams bright afternoon sunlight. The kitten has a soft, dense coat with distinct black stripes across its forehead, muzzle, chest, and large blue- eyes wide, curiouse and slightly upright ears, with its front paws resting on its chest. Its body is curled, its tipers, nose bent, and looping, showing a soft, plush texture. The animal lies below, with its rounded paws pressed against a textured, olive-{}-brown ground. The white plaster malll is set against the warm-toneed background, displaying a grain and subtle brushed woodwork. Behind the kitten, parts of the windows have horizontal frosted white panes, with a golden-brown frame suggesting a decorative interior setting. Sunlight enters in bright, diffused beam, illuminate dust motes and air light particles across the scene, creating a shallow depth of field that separates the image from the blurred environment where elements softly. The lighting createss gentle, warm shadows on the windowsill beneath the kitten, casting a the contrasting golden tones on the sunlit surface. The overall color palette is warm and natural, highlighting the contrast between the earthy tones, the wooden windowsill, and the soft, rendered lighting with smooth gradients, emphasizing the tactile quality of the kitten's fur. The composition is intimate, focusing on the kitten as the immediate subject, while the background remains slightly softer to enhance the charm of the environment. The image utilizes a shallow depth of field, capturing the kitten in sharp focus while without allowing the immediate visual field to exclude the upper body and how the morning sun into the frame. The overhead light casts a soft, irregular ridge across the frame that contrasts sharply with the smooth texture of the wooden windowsill and  gentle diagonal shadows toward the natural daylight. \\
		\bottomrule
	\end{tabularx}
	\caption{\textbf{End-to-end $P$--$D$--$I$ rollouts from the 400k checkpoints.} In each row, the model samples a continuous description $D$ from the prompt $P$ alone (\texttt{TEXT\_FLOW}, CFG~2) and generates the $512\times 512$ image $I$ directly from $(P,D)$ (\texttt{IMAGE\_FLOW}, 100 Euler steps, CFG~6). The parallel read-out $d$ (\texttt{TEXT\_DECODE}) of that same $D$ is shown verbatim in full up to the first EOS token without post-editing.}
	\label{fig:pdi_rollouts}
\end{figure}

\clearpage
\subsection{Gallery and teaser}
\label{app:gallery}

\newcommand{\g}[2]{\raisebox{\dimexpr-\height+1.7ex\relax}{\includegraphics[width=1.85cm]{figures/gallery/#1_#2.jpg}}}

\begin{figure}[H]
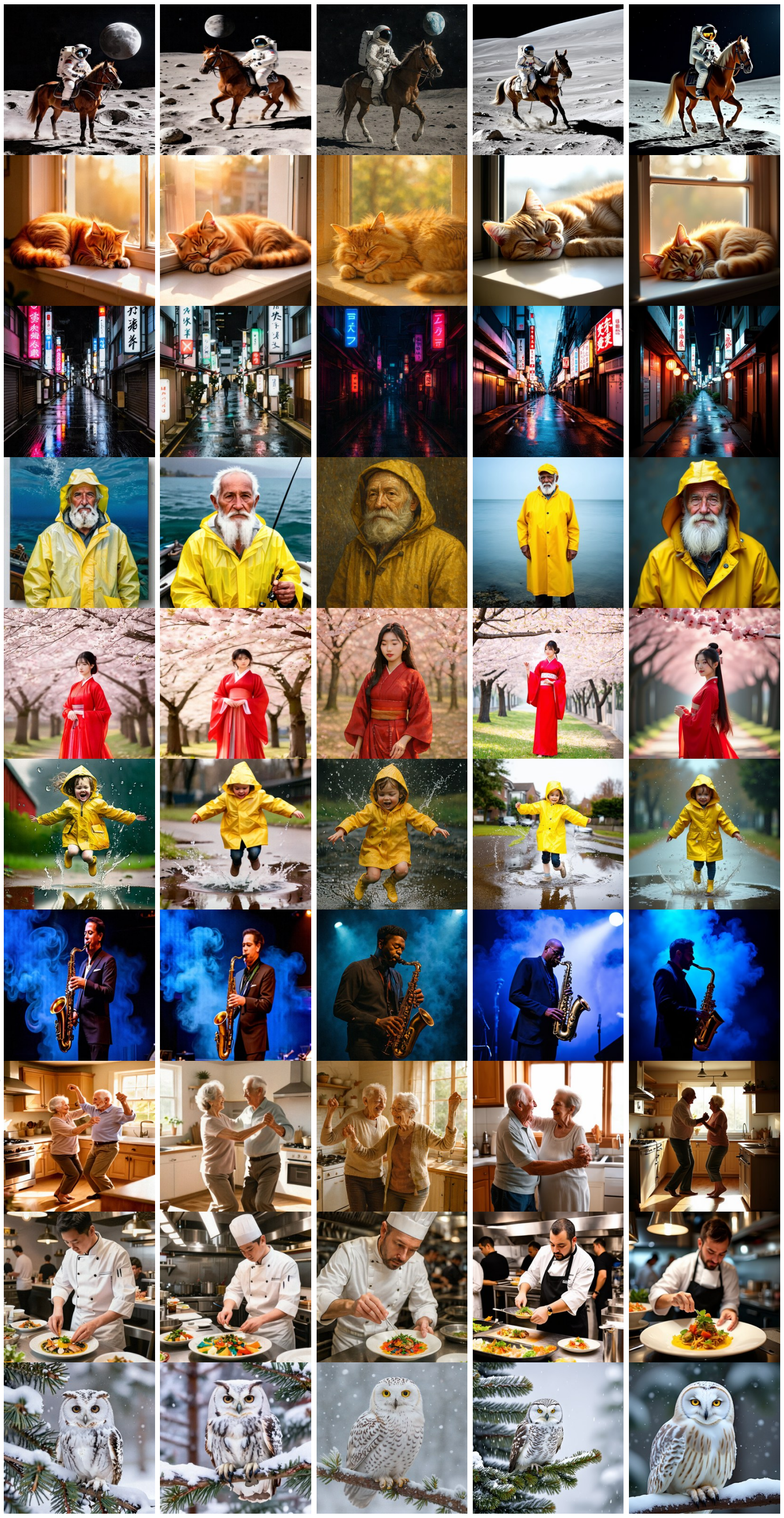

	\centering
	\footnotesize
	\setlength{\tabcolsep}{1.0pt}
	\begin{tabular}{@{}p{6.0cm} c c c c c@{}}
		\toprule
		Prompt & \shortstack{DRAFT\\\scriptsize(ours)} & \shortstack{\DR\\\scriptsize(ours)} & \shortstack{MiniT2I\\\scriptsize-L/16} & \shortstack{SD3\\\scriptsize-Medium} & \shortstack{PixelFlow\\\scriptsize-XL/4} \\
		\midrule
		1. an astronaut riding a horse on the moon & \g{DRAFT}{01} & \g{DRAFT-R}{01} & \g{MiniT2I}{01} & \g{SD3-Medium}{01} & \g{PixelFlow}{01} \\[1.5pt]
		2. a fluffy orange cat sleeping on a windowsill in warm afternoon light & \g{DRAFT}{02} & \g{DRAFT-R}{02} & \g{MiniT2I}{02} & \g{SD3-Medium}{02} & \g{PixelFlow}{02} \\[1.5pt]
		3. a narrow street in Tokyo at night with glowing neon signs and wet pavement & \g{DRAFT}{03} & \g{DRAFT-R}{03} & \g{MiniT2I}{03} & \g{SD3-Medium}{03} & \g{PixelFlow}{03} \\[1.5pt]
		4. a portrait of an old fisherman with a white beard wearing a yellow raincoat & \g{DRAFT}{04} & \g{DRAFT-R}{04} & \g{MiniT2I}{04} & \g{SD3-Medium}{04} & \g{PixelFlow}{04} \\[1.5pt]
		5. a young woman in a red hanfu standing under blooming cherry trees in soft spring light & \g{DRAFT}{05} & \g{DRAFT-R}{05} & \g{MiniT2I}{05} & \g{SD3-Medium}{05} & \g{PixelFlow}{05} \\[1.5pt]
		6. a little girl in a yellow raincoat jumping into a puddle with splashing water, cinematic photo & \g{DRAFT}{06} & \g{DRAFT-R}{06} & \g{MiniT2I}{06} & \g{SD3-Medium}{06} & \g{PixelFlow}{06} \\[1.5pt]
		7. a jazz musician playing a saxophone on a dimly lit stage with blue smoke & \g{DRAFT}{07} & \g{DRAFT-R}{07} & \g{MiniT2I}{07} & \g{SD3-Medium}{07} & \g{PixelFlow}{07} \\[1.5pt]
		8. an elderly couple dancing in a sunlit kitchen, candid photograph & \g{DRAFT}{08} & \g{DRAFT-R}{08} & \g{MiniT2I}{08} & \g{SD3-Medium}{08} & \g{PixelFlow}{08} \\[1.5pt]
		9. a chef carefully plating a colorful dish in a busy restaurant kitchen & \g{DRAFT}{09} & \g{DRAFT-R}{09} & \g{MiniT2I}{09} & \g{SD3-Medium}{09} & \g{PixelFlow}{09} \\[1.5pt]
		10. a snowy owl perched on a pine branch during gentle snowfall, close-up & \g{DRAFT}{10} & \g{DRAFT-R}{10} & \g{MiniT2I}{10} & \g{SD3-Medium}{10} & \g{PixelFlow}{10} \\[1.5pt]
		\bottomrule
	\end{tabular}
	\caption{\textbf{Five models on 30 prompts.} SD3-Medium and PixelFlow-XL/4 generate at $1{,}024\times1{,}024$, the others at $512\times512$. All outputs are unretouched and displayed at the same size (\cref{tab:protocol}).}
	\label{fig:gallery}
\end{figure}

\clearpage

\begin{figure}[H]
	\centering
	\footnotesize
	\setlength{\tabcolsep}{1.0pt}
	\begin{tabular}{@{}p{6.0cm} c c c c c@{}}
		\toprule
		Prompt & \shortstack{DRAFT\\\scriptsize(ours)} & \shortstack{\DR\\\scriptsize(ours)} & \shortstack{MiniT2I\\\scriptsize-L/16} & \shortstack{SD3\\\scriptsize-Medium} & \shortstack{PixelFlow\\\scriptsize-XL/4} \\
		\midrule
		11. two red pandas eating bamboo on a mossy tree branch & \g{DRAFT}{11} & \g{DRAFT-R}{11} & \g{MiniT2I}{11} & \g{SD3-Medium}{11} & \g{PixelFlow}{11} \\[1.5pt]
		12. a golden retriever puppy running through a field of sunflowers at sunset & \g{DRAFT}{12} & \g{DRAFT-R}{12} & \g{MiniT2I}{12} & \g{SD3-Medium}{12} & \g{PixelFlow}{12} \\[1.5pt]
		13. a hummingbird hovering beside a bright pink hibiscus flower, macro photography & \g{DRAFT}{13} & \g{DRAFT-R}{13} & \g{MiniT2I}{13} & \g{SD3-Medium}{13} & \g{PixelFlow}{13} \\[1.5pt]
		14. a sea turtle swimming over a coral reef with rays of sunlight coming through the water & \g{DRAFT}{14} & \g{DRAFT-R}{14} & \g{MiniT2I}{14} & \g{SD3-Medium}{14} & \g{PixelFlow}{14} \\[1.5pt]
		15. a medieval stone castle on a cliff above a misty valley at sunrise & \g{DRAFT}{15} & \g{DRAFT-R}{15} & \g{MiniT2I}{15} & \g{SD3-Medium}{15} & \g{PixelFlow}{15} \\[1.5pt]
		16. a Santorini street with white houses, blue domes and pink bougainvillea & \g{DRAFT}{16} & \g{DRAFT-R}{16} & \g{MiniT2I}{16} & \g{SD3-Medium}{16} & \g{PixelFlow}{16} \\[1.5pt]
		17. a futuristic city skyline with flying vehicles at dusk & \g{DRAFT}{17} & \g{DRAFT-R}{17} & \g{MiniT2I}{17} & \g{SD3-Medium}{17} & \g{PixelFlow}{17} \\[1.5pt]
		18. a cozy reading nook with a green armchair, a floor lamp and shelves full of books & \g{DRAFT}{18} & \g{DRAFT-R}{18} & \g{MiniT2I}{18} & \g{SD3-Medium}{18} & \g{PixelFlow}{18} \\[1.5pt]
		19. a wooden cabin beside a mountain lake in autumn, with orange trees reflected in the water & \g{DRAFT}{19} & \g{DRAFT-R}{19} & \g{MiniT2I}{19} & \g{SD3-Medium}{19} & \g{PixelFlow}{19} \\[1.5pt]
		20. a white lighthouse on a rocky coast under a dramatic stormy sky & \g{DRAFT}{20} & \g{DRAFT-R}{20} & \g{MiniT2I}{20} & \g{SD3-Medium}{20} & \g{PixelFlow}{20} \\[1.5pt]
		\bottomrule
	\end{tabular}
	\ContinuedFloat
	\caption[]{\textbf{(continued)}}
\end{figure}

\clearpage

\begin{figure}[H]
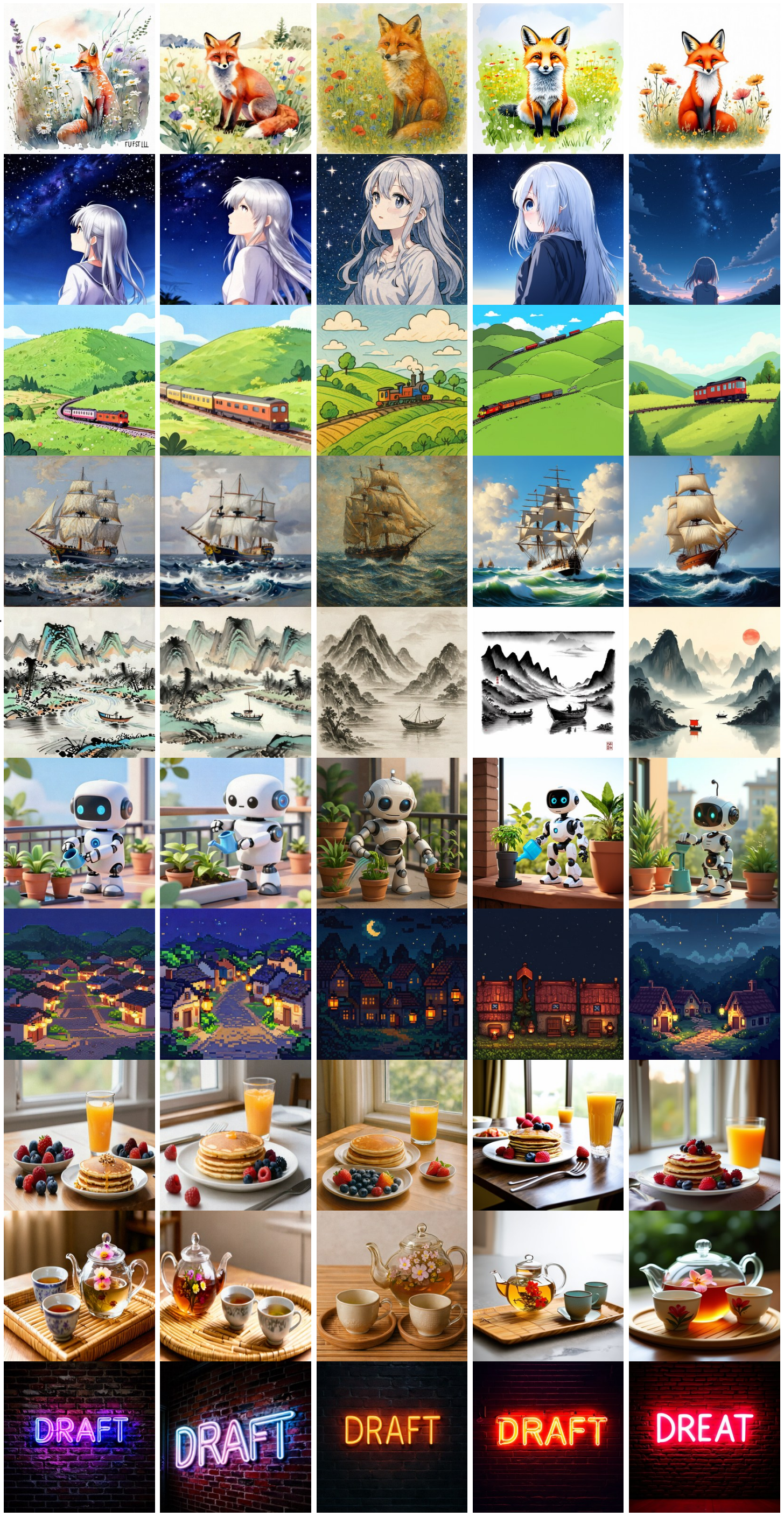

	\centering
	\footnotesize
	\setlength{\tabcolsep}{1.0pt}
	\begin{tabular}{@{}p{6.0cm} c c c c c@{}}
		\toprule
		Prompt & \shortstack{DRAFT\\\scriptsize(ours)} & \shortstack{\DR\\\scriptsize(ours)} & \shortstack{MiniT2I\\\scriptsize-L/16} & \shortstack{SD3\\\scriptsize-Medium} & \shortstack{PixelFlow\\\scriptsize-XL/4} \\
		\midrule
		21. a watercolor painting of a fox sitting in a field of wildflowers & \g{DRAFT}{21} & \g{DRAFT-R}{21} & \g{MiniT2I}{21} & \g{SD3-Medium}{21} & \g{PixelFlow}{21} \\[1.5pt]
		22. an anime-style illustration of a girl with silver hair looking at a starry night sky & \g{DRAFT}{22} & \g{DRAFT-R}{22} & \g{MiniT2I}{22} & \g{SD3-Medium}{22} & \g{PixelFlow}{22} \\[1.5pt]
		23. a hand-drawn animation style countryside with a small train crossing a green hill & \g{DRAFT}{23} & \g{DRAFT-R}{23} & \g{MiniT2I}{23} & \g{SD3-Medium}{23} & \g{PixelFlow}{23} \\[1.5pt]
		24. an oil painting of a sailing ship in rough seas & \g{DRAFT}{24} & \g{DRAFT-R}{24} & \g{MiniT2I}{24} & \g{SD3-Medium}{24} & \g{PixelFlow}{24} \\[1.5pt]
		25. a traditional Chinese ink painting of mountains, a river and a lone fishing boat & \g{DRAFT}{25} & \g{DRAFT-R}{25} & \g{MiniT2I}{25} & \g{SD3-Medium}{25} & \g{PixelFlow}{25} \\[1.5pt]
		26. a 3D render of a cute robot watering plants on a balcony & \g{DRAFT}{26} & \g{DRAFT-R}{26} & \g{MiniT2I}{26} & \g{SD3-Medium}{26} & \g{PixelFlow}{26} \\[1.5pt]
		27. a pixel art scene of a small village at night with lanterns & \g{DRAFT}{27} & \g{DRAFT-R}{27} & \g{MiniT2I}{27} & \g{SD3-Medium}{27} & \g{PixelFlow}{27} \\[1.5pt]
		28. a breakfast table with pancakes, fresh berries and a glass of orange juice by a window & \g{DRAFT}{28} & \g{DRAFT-R}{28} & \g{MiniT2I}{28} & \g{SD3-Medium}{28} & \g{PixelFlow}{28} \\[1.5pt]
		29. a glass teapot with blooming flower tea next to two ceramic cups on a bamboo tray & \g{DRAFT}{29} & \g{DRAFT-R}{29} & \g{MiniT2I}{29} & \g{SD3-Medium}{29} & \g{PixelFlow}{29} \\[1.5pt]
		30. a neon sign that says ``DRAFT'' glowing on a dark brick wall & \g{DRAFT}{30} & \g{DRAFT-R}{30} & \g{MiniT2I}{30} & \g{SD3-Medium}{30} & \g{PixelFlow}{30} \\[1.5pt]
		\bottomrule
	\end{tabular}
	\ContinuedFloat
	\caption[]{\textbf{(continued)}}
\end{figure}

\clearpage
\paragraph{Teaser.}
\label{app:teaser}
See \cref{tab:j2}.

\begin{table}[H]
	\caption{\textbf{Prompts of \cref{fig:teaser}.} Positions are numbered from left to right and top to bottom, with the large image in the top-left $2\times2$ block as position 1.}
	\label{tab:j2}
	\centering
	\footnotesize
	\begin{tabularx}{\textwidth}{@{}r Y@{}}
		\toprule
		Pos. & Prompt \\
		\midrule
		1 & a cute anime ``DRAFT'' sign on a country path, with grass and vines, sunny daytime \\
		2 & A watercolor illustration of a baby panda hugging a bamboo stalk, gentle green and gray washes, white paper background. \\
		3 & a bouquet of sunflowers in a blue vase, impressionist oil painting \\
		4 & Layered paper-cut illustration of a red fox crossing a snowy wooden bridge beneath a pale blue moon, pine forest, crisp paper textures. \\
		5 & 16-bit pixel art of a coastal town at dusk, a red lighthouse, three little sailboats, and shimmering reflections on calm water. \\
		6 & a low-poly illustration of a deer in a forest \\
		7 & a vintage travel poster of a mountain railway with the word ``ALPS'' \\
		8 & A small blue robot handing a yellow umbrella to a girl in a red raincoat on a rainy cobblestone street, charming 3D animated film style. \\
		9 & a cyberpunk portrait of a woman with neon reflections on her face \\
		10 & a koi pond with water lilies seen from above \\
		11 & A transparent glass hummingbird hovering beside a red hibiscus, tiny golden gears visible inside its body, macro photography, realistic reflections. \\
		12 & An isometric clay miniature of a cozy treehouse bakery, a bear baker preparing three pastries, warm window lights, handcrafted stop-motion look. \\
		13 & hot air balloons floating over a valley at dawn \\
		14 & The Forbidden City in Beijing at golden hour, a grand red palace hall with a double-eaved golden glazed-tile roof on a white marble terrace, red walls, clear blue sky, wide-angle photography. \\
		15 & The Shanghai skyline at night seen from the Bund, the Oriental Pearl Tower in the center glowing magenta, neon-lit towers, light trails of boats on the Huangpu River, deep blue sky, cinematic wide shot. \\
		16 & A square road sign rotated 45 degrees into a diamond shape, bright red background with a white silhouette of a howling wolf, mounted on a metal pole beside a pine forest road, soft daylight. \\
		17 & A diver in a yellow suit exploring a submerged library, floating books, colorful fish, and sunbeams streaming through arched windows, cinematic lighting. \\
		18 & A fluffy orange tabby kitten sleeping lazily on a sunlit wooden windowsill, warm afternoon sunlight, soft fur detail, shallow depth of field. \\
		19 & a portrait of a young man with curly hair and round glasses, soft studio lighting \\
		20 & A rocket lifting off from a launch pad at dusk, brilliant orange flame and billowing white smoke clouds, a launch tower beside it, dramatic sky, telephoto photography. \\
		21 & a desert road leading to red rock formations under the Milky Way \\
		\bottomrule
	\end{tabularx}
\end{table}

\newlength{\cellw}\newlength{\cellgap}
\newcommand{\ccell}[1]{\includegraphics[width=\cellw,height=\cellw]{figures/cases_cells/#1.jpg}}
\newcommand{\cellhead}[1]{\hbox to \cellw{\hss\strut #1\hss}}
\newcommand{\cfour}[2]{\ccell{#1_s#2_cont}\kern\cellgap\ccell{#1_s#2_text}\kern\cellgap\ccell{#1_s#2_empty}\kern\cellgap\ccell{#1_s#2_donly}}
\newcommand{\cfourhead}{\cellhead{$P{+}D$}\kern\cellgap\cellhead{$P{+}E(d)$}\kern\cellgap\cellhead{$P$ only}\kern\cellgap\cellhead{$D$ only}}
\newcommand{\csix}[2]{\cfour{#1}{#2}\kern\cellgap\ccell{#1_s#2_e1}\kern\cellgap\ccell{#1_s#2_e2}}
\newcommand{\csixhead}{\cfourhead\kern\cellgap\cellhead{edit 1}\kern\cellgap\cellhead{edit 2}}
\newcommand{\cspan}[2]{\hbox to \dimexpr#1\cellw+#1\cellgap-\cellgap\relax{\hss\strut #2\hss}}
\newcommand{\crow}[4]{\hbox{\hbox to 13pt{\hss\vbox to \cellw{\vss\hbox{\footnotesize #1}\vss}\kern3pt}\csix{#2}{#3}\kern4pt\csix{#2}{#4}}\kern\cellgap}

\section{RQ2: Slot dependence, interfaces, audit, and editing}
\label{app:rq2}

\subsection{Emptying the \texorpdfstring{$D$}{D} slot and comparing the two interfaces}
\label{app:control}

\begin{table}[H]
	\caption{\textbf{GenEval by category and both overall scores for \cref{tab:slot}} (default 100 text steps). Rows (a) to (c) keep the same $P$ condition, and row (d) masks the $P$ slot in the image stage. The empty slot does not sample $D$, so its values do not depend on the number of text steps.}
	\label{tab:f1}
	\centering
	\footnotesize
	\setlength{\tabcolsep}{3.2pt}
	\begin{tabular*}{\linewidth}{@{\extracolsep{\fill}}l c c c c c c c @{\hskip 16pt} c@{}}
			\toprule
			 & \multicolumn{7}{c}{GenEval} & \\
			\cmidrule(lr){2-8}
			Content of the $D$ slot & Overall & Position & Colors & Color attr. & Counting & Two obj. & Single obj. & DPG-Bench \\
			\midrule
			(a) continuous $D$, used directly & 64.46 & 28.25 & 85.37 & 49.00 & 53.44 & 74.75 & 95.94 & 81.87 \\
			(b) read-out of $D$, re-encoded & 62.66 & 23.00 & 82.71 & 52.00 & 49.69 & 73.23 & 95.31 & 82.36 \\
			(c) empty slot & 40.89 & 8.50 & 72.34 & 15.00 & 37.81 & 29.80 & 81.88 & 79.15 \\
			(d) continuous $D$ only, $P$ slot masked & 61.47 & 22.25 & 80.32 & 43.75 & 50.62 & 76.26 & 95.62 & 79.54 \\
			\bottomrule
		\end{tabular*}
\end{table}

\begin{figure}[H]
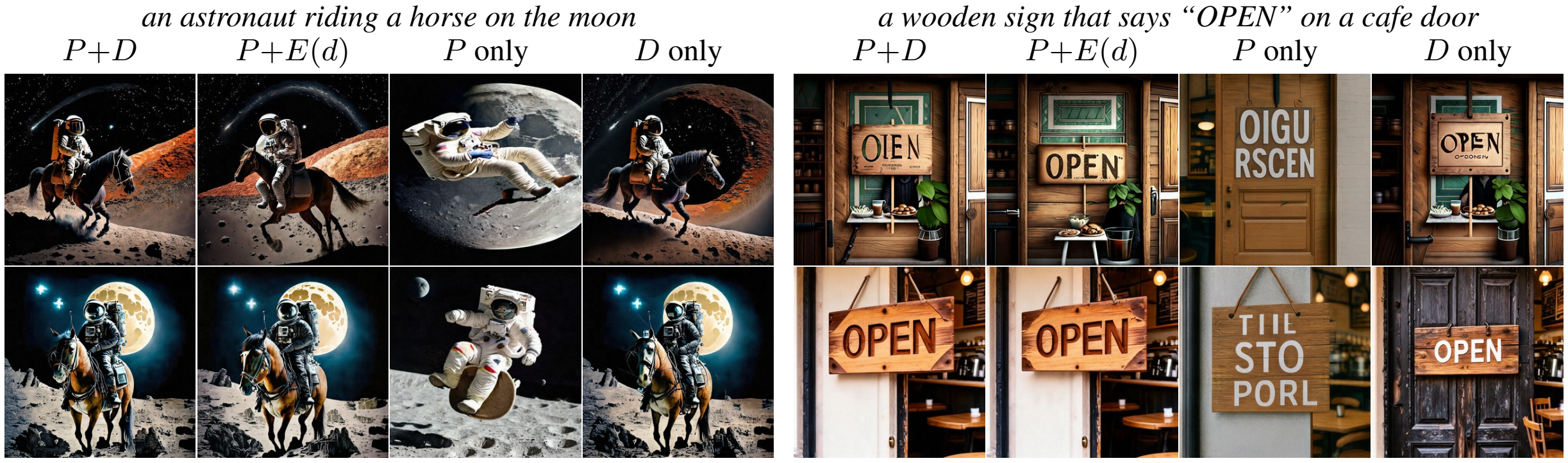

	\centering
	\setlength{\cellw}{56pt}\setlength{\cellgap}{0.6pt}\small
	\centerline{\vbox{\offinterlineskip
		\hbox{\cspan{4}{\emph{an astronaut riding a horse on the moon}}\kern6pt\cspan{4}{\emph{a wooden sign that says ``OPEN'' on a cafe door}}}
		\hbox{\cfourhead\kern6pt\cfourhead}
		\kern1pt
		\hbox{\cfour{show_astronaut}{0}\kern6pt\cfour{show_sign}{0}}\kern\cellgap
		\hbox{\cfour{show_astronaut}{1}\kern6pt\cfour{show_sign}{1}}}}
	\caption{\textbf{Image conditions for DRAFT.} Each row fixes the seed for each prompt. $E(d)$ re-encodes the read-out. The last two columns of each group mask $D$ and $P$, respectively. Inspect the horse (left) and the lettering (right).}
	\label{fig:verdictcases}
\end{figure}

On GenEval, removing $D$ hurts two-object composition and color attribution most. On DPG-Bench, using both inputs improves on either alone by 2.33--2.72 points. At 100 text steps, switching to re-encoded text changes both scores by at most 1.80 points (\cref{tab:f1}).
The $D$-only run used different hardware from the other rows. A default \DR rerun on that hardware differed by $+1.19$ GenEval points.
\Cref{tab:o1} uses a 240-prompt subset. At one step, re-encoding improves GenEval by 10.83 points.

\begin{table}[H]
	\caption{\textbf{Continuous $D$ versus the re-encoded read-out for DRAFT at few text steps,} on a subset of 240 GenEval prompts with 4 images each, with matched groups and seeds. Subset scores are reported independently of the full set.}
	\label{tab:o1}
	\centering
	\small
	\setlength{\tabcolsep}{4pt}
	\begin{tabular*}{\linewidth}{@{\extracolsep{\fill}}c c c c@{}}
			\toprule
			Text steps & (a) continuous $D$ & (b) read-out, re-encoded & (a) $-$ (b) \\
			\midrule
			16 & 61.56 & 60.52 & +1.04 \\
			8 & 58.85 & 59.90 & $-$1.05 \\
			4 & 60.31 & 58.96 & +1.35 \\
			2 & 58.54 & 54.69 & +3.85 \\
			1 & 32.29 & 43.12 & $-$10.83 \\
			\bottomrule
		\end{tabular*}
\end{table}

\clearpage

\subsection{Auditing the read-out}
\label{app:audit}

\begin{table}[H]
	\caption{\textbf{Per-image GenEval pass rates of the continuous and re-encoded text interfaces grouped by read-out lexical completeness} (DRAFT, 100 text steps, 2,212 prompt- and seed-matched pairs). Read-outs from the text-interface run are grouped by whether they retain all checked requirements (object names, count/color adjacency, and position words) or miss at least one. The two-sample missing group of Single object is omitted.}
	\label{tab:f3}
	\centering
	\small
	\setlength{\tabcolsep}{4pt}
	\begin{tabular*}{\linewidth}{@{\extracolsep{\fill}}l c c c c@{}}
			\toprule
			Category & Samples & Retained & \shortstack{Accuracy when retained\\(continuous / text)} & \shortstack{Accuracy when missing\\(continuous / text)} \\
			\midrule
			Single object & 320 & 99.4\% & 95.3\% / 95.3\% & --- \\
			Two objects & 396 & 94.9\% & 77.7\% / 76.3\% & 20.0\% / 15.0\% \\
			Counting & 320 & 93.1\% & 52.0\% / 51.0\% & 31.8\% / 31.8\% \\
			Colors & 376 & 87.5\% & 85.4\% / 84.5\% & 72.3\% / 70.2\% \\
			Position & 400 & 86.0\% & 23.8\% / 25.0\% & 8.9\% / 10.7\% \\
			Color attribution & 400 & 77.0\% & 58.8\% / 61.0\% & 18.5\% / 21.7\% \\
			\midrule
			All & 2212 & 89.2\% & 65.6\% / 65.6\% & 28.9\% / 29.7\% \\
			\bottomrule
		\end{tabular*}
\end{table}

The 239 flagged read-outs span 173 prompts, with just 20 flagged images in the two-object category. The paired pass-rate difference (continuous minus re-encoded) is 0.00 percentage points for complete read-outs and $-0.84$ for flagged ones.
Even when the read-out retains all checked terms, only 23.8\% of continuous-interface images pass Position. The check uses GenEval metadata. It can miss synonyms or accept a color bound to the wrong object. Prompt difficulty may also differ between groups.

\subsection{Editing the read-out}
\label{app:edit}

\begin{figure}[p]
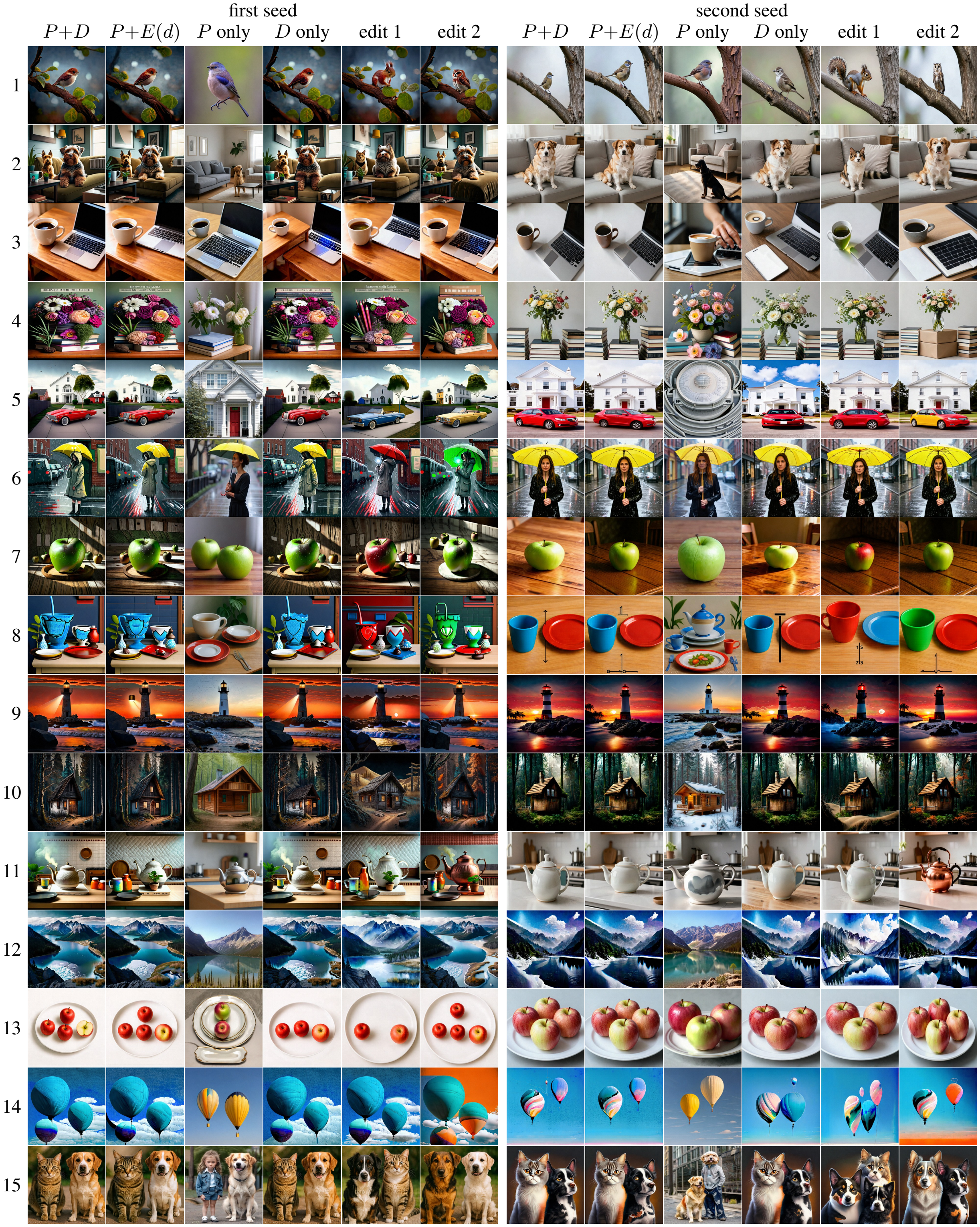

	\centering
	\setlength{\cellw}{36.4pt}\setlength{\cellgap}{0.5pt}\small
	\centerline{\vbox{\offinterlineskip
		\hbox{\kern13pt\cspan{6}{first seed}\kern4pt\cspan{6}{second seed}}
		\hbox{\kern13pt\csixhead\kern4pt\csixhead}
		\kern1pt
		\crow{1}{object_bird}{0}{1}
		\crow{2}{object_dog}{0}{1}
		\crow{3}{object_cup}{2}{1}
		\crow{4}{position_book_vase}{0}{1}
		\crow{5}{color_car}{0}{3}
		\crow{6}{color_umbrella}{0}{2}
		\crow{7}{color_apple}{0}{3}
		\crow{8}{attr_two_objects}{0}{3}
		\crow{9}{scene_lighthouse}{0}{1}
		\crow{10}{scene_cabin}{0}{1}
		\crow{11}{material_teapot}{0}{1}
		\crow{12}{style_mountain}{0}{1}
		\crow{13}{count_apples}{3}{1}
		\crow{14}{count_balloons}{0}{1}
		\crow{15}{position_cat_dog}{3}{1}}}
	\caption{\textbf{Read-out edits for the 15 prompts in \cref{tab:g1}.} Each seed shows the four conditions in \cref{fig:verdictcases} followed by the two edits. Compare each edit with $P{+}E(d)$ for the same seed.}
	\label{fig:edit}
\end{figure}

\begin{table}[H]
	\caption{\textbf{Edit judgements for the images of \cref{fig:edit}.} The two symbols in a cell are the two seeds of the figure, in the same order: \ok{} as intended, \partok{} partly, \no{} not achieved. A dash marks an intervention that cannot be decided, because the read-out of that seed names the two animals inconsistently.}
	\label{tab:g1}
	\centering
	\footnotesize
	\setlength{\tabcolsep}{3.5pt}
	\renewcommand{\arraystretch}{1.04}
	\resizebox{\textwidth}{!}{%
	\begin{tabular}{@{}c l l l c l c@{}}
			\toprule
			\# & Category & Prompt & Edit 1 & Result & Edit 2 & Result \\
			\midrule
			1 & Object & a small bird standing on a tree branch & bird $\rightarrow$ squirrel & \ok{} \ok{} & bird $\rightarrow$ owl & \ok{} \ok{} \\
			2 & Object & a dog sitting on a sofa in a living room & dog $\rightarrow$ cat & \partok{} \ok{} & sofa $\rightarrow$ bed & \ok{} \no{} \\
			3 & Object & a cup of coffee next to a laptop on a desk & coffee $\rightarrow$ green tea & \ok{} \ok{} & laptop $\rightarrow$ book & \partok{} \partok{} \\
			4 & Object & a vase of flowers on top of a stack of books & flowers $\rightarrow$ pencils & \partok{} \no{} & books $\rightarrow$ boxes & \partok{} \ok{} \\
			5 & Color & a red car parked in front of a white house & red $\rightarrow$ blue & \ok{} \no{} & red $\rightarrow$ yellow & \ok{} \partok{} \\
			6 & Color & a woman holding a yellow umbrella on a rainy street & yellow $\rightarrow$ red & \ok{} \no{} & yellow $\rightarrow$ green & \ok{} \no{} \\
			7 & Color & a green apple on a wooden table & green $\rightarrow$ red & \ok{} \partok{} & wooden $\rightarrow$ marble & \ok{} \no{} \\
			8 & Color attribution & a blue cup and a red plate on a table & blue / red swapped & \ok{} \ok{} & blue $\rightarrow$ green & \ok{} \ok{} \\
			9 & Scene & a lighthouse on a rocky coast at sunset & sunset $\rightarrow$ night & \ok{} \ok{} & add snow & \ok{} \ok{} \\
			10 & Scene & a wooden cabin in a forest & forest $\rightarrow$ desert & \ok{} \partok{} & change to autumn & \ok{} \ok{} \\
			11 & Material & a ceramic teapot on a kitchen counter & ceramic $\rightarrow$ glass & \partok{} \no{} & ceramic $\rightarrow$ copper & \ok{} \ok{} \\
			12 & Style & a photo of a mountain lake & photo $\rightarrow$ watercolor & \ok{} \ok{} & lake frozen & \no{} \no{} \\
			13 & Count & three apples on a plate & three $\rightarrow$ two & \ok{} \no{} & three $\rightarrow$ five & \no{} \no{} \\
			14 & Count & two balloons floating in a blue sky & two $\rightarrow$ four & \no{} \partok{} & sky: blue $\rightarrow$ orange & \ok{} \partok{} \\
			15 & Position & a cat on the left and a dog on the right & left / right swapped & \ok{} --- & cat / dog swapped & \partok{} --- \\
			\bottomrule
		\end{tabular}}
\end{table}

Of six count edits, one succeeded fully and one partially. In row 5, replacing every occurrence of \emph{red} changes both the car and the house for the first seed. \Cref{tab:g1} reports human judgments. The automated CLIP test uses all 60 pairs (Appendix~\ref{app:draftr_rq2}).

\clearpage
\subsection{Round-trip fidelity and interpolation}
\label{app:roundtrip}

At 100 text steps, DRAFT achieves a sequence-level exact match rate of 58.09\% after re-encoding and decoding $d$. A match requires every token in the recovered sequence to agree with the original read-out.

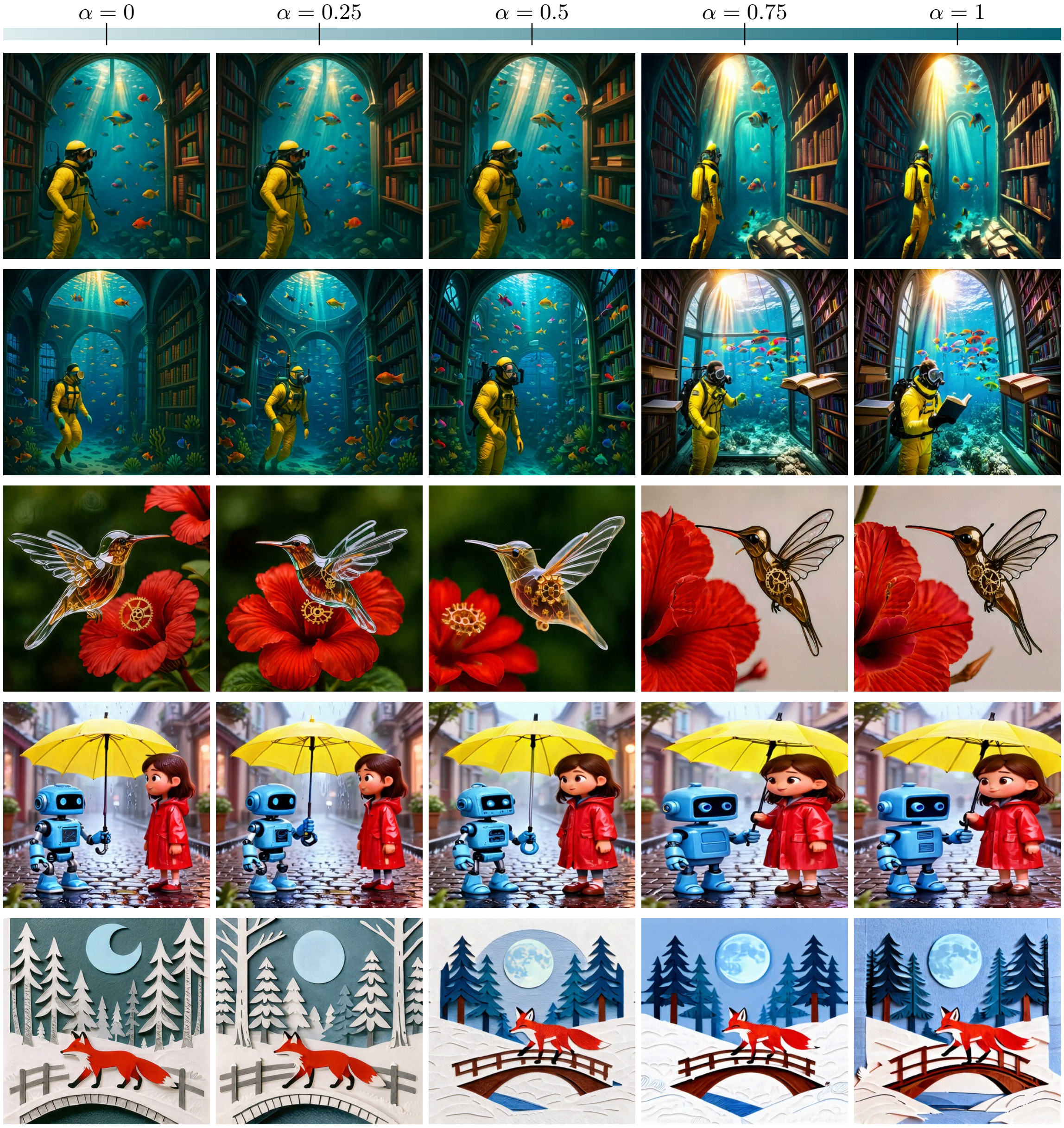
\begin{figure}[H]
	\centering
	\newcommand{\strip}[2]{\includegraphics[width=\dimexpr0.1776\textwidth+0.16pt\relax]{figures/interp/#1_#2_a000.jpg} &
		\includegraphics[width=\dimexpr0.1776\textwidth+0.16pt\relax]{figures/interp/#1_#2_a025.jpg} &
		\includegraphics[width=\dimexpr0.1776\textwidth+0.16pt\relax]{figures/interp/#1_#2_a050.jpg} &
		\includegraphics[width=\dimexpr0.1776\textwidth+0.16pt\relax]{figures/interp/#1_#2_a075.jpg} &
		\includegraphics[width=\dimexpr0.1776\textwidth+0.16pt\relax]{figures/interp/#1_#2_a100.jpg}}
	\setlength{\tabcolsep}{1.4pt}
	\begin{tikzpicture}[x={\dimexpr0.888\textwidth+12pt\relax},y=1pt]
		\shade[left color=hlC!12,right color=hlC!85!black] (0,0) rectangle (1,5);
		\foreach \x/\a in {0.0974/0,0.2987/0.25,0.5/0.5,0.7013/0.75,0.9026/1} {
			\draw[line width=0.5pt] (\x,-2) -- (\x,7);
			\node[above,inner sep=1.5pt,font=\small] at (\x,7) {$\alpha=\a$};}
	\end{tikzpicture}\\[2pt]
	\begin{tabular}{@{}*{5}{c}@{}}
		\strip{DRAFT-R}{p01} \\[1pt]
		\strip{DRAFT}{p01} \\[1pt]
		\strip{DRAFT}{p02} \\[1pt]
		\strip{DRAFT}{p03} \\[1pt]
		\strip{DRAFT}{p04}
	\end{tabular}
	\caption{\textbf{Interpolation between descriptions from text seeds 42 and 4242.} Each row fixes the prompt and image seed (1001) and varies $D_\alpha=(1-\alpha)D^{(1)}+\alpha D^{(2)}$. Top row, \DR on the underwater library. Below, DRAFT on the library, hummingbird, robot and fox.}
	\label{fig:interpall}
\end{figure}

\paragraph{Interpolation along continuous $D$ and the two random sources.}
\label{app:interp}
\Cref{fig:interpall} varies $D$ between two endpoints. \Cref{fig:grid3} crosses three text seeds with three image seeds for each of the same four prompts.

\begin{figure}[H]
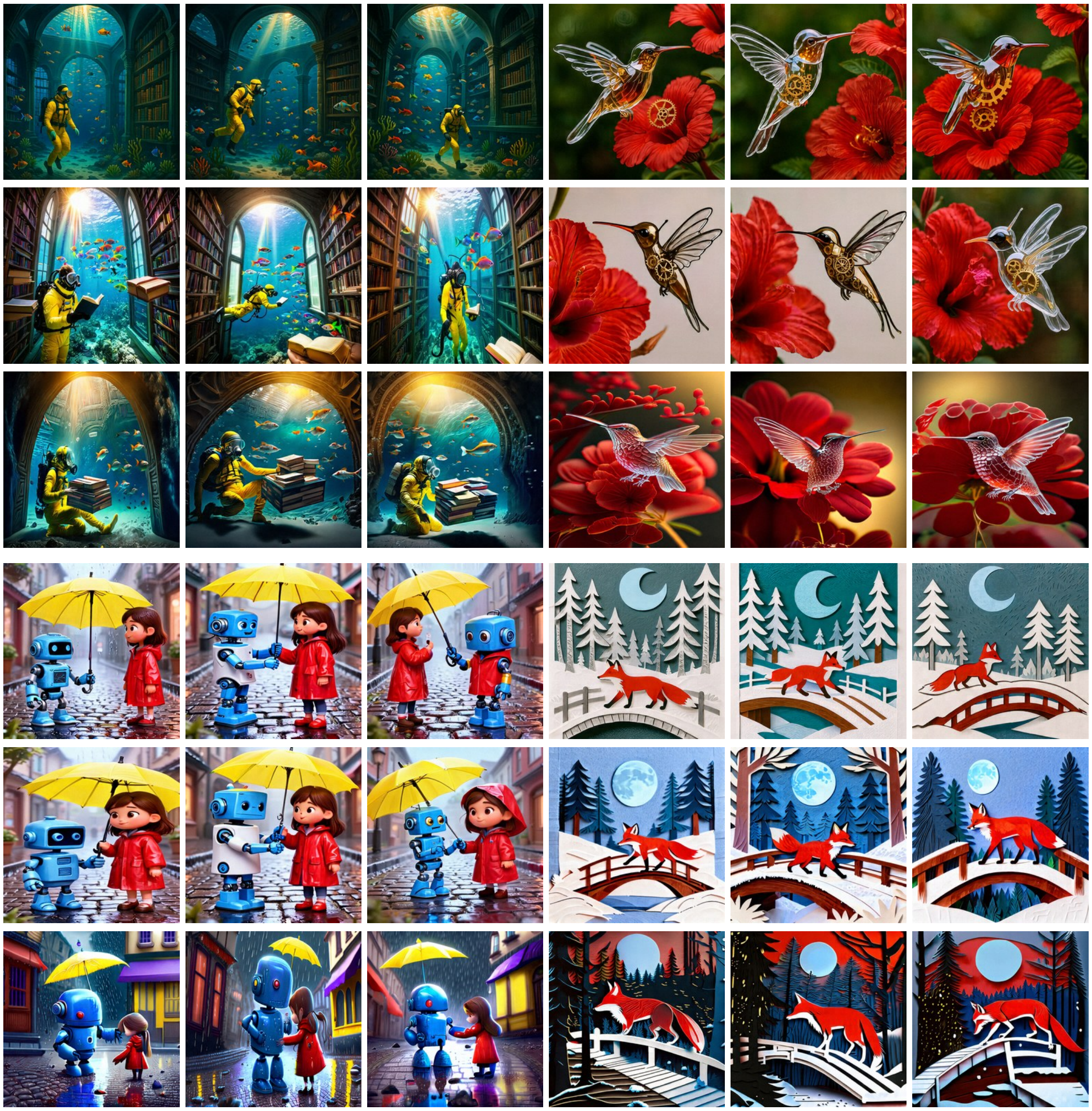

	\centering
	\newcommand{\gi}[3]{\includegraphics[width=0.148\textwidth]{figures/grid3/DRAFT_p#1_d#2_i#3.jpg}}
	\setlength{\tabcolsep}{1.2pt}
	\begin{tabular}{@{}ccc ccc@{}}
		\gi{01}{0}{1001} & \gi{01}{0}{1002} & \gi{01}{0}{1003} & \gi{02}{0}{1001} & \gi{02}{0}{1002} & \gi{02}{0}{1003} \\
		\gi{01}{1}{1001} & \gi{01}{1}{1002} & \gi{01}{1}{1003} & \gi{02}{1}{1001} & \gi{02}{1}{1002} & \gi{02}{1}{1003} \\
		\gi{01}{2}{1001} & \gi{01}{2}{1002} & \gi{01}{2}{1003} & \gi{02}{2}{1001} & \gi{02}{2}{1002} & \gi{02}{2}{1003} \\[3pt]
		\gi{03}{0}{1001} & \gi{03}{0}{1002} & \gi{03}{0}{1003} & \gi{04}{0}{1001} & \gi{04}{0}{1002} & \gi{04}{0}{1003} \\
		\gi{03}{1}{1001} & \gi{03}{1}{1002} & \gi{03}{1}{1003} & \gi{04}{1}{1001} & \gi{04}{1}{1002} & \gi{04}{1}{1003} \\
		\gi{03}{2}{1001} & \gi{03}{2}{1002} & \gi{03}{2}{1003} & \gi{04}{2}{1001} & \gi{04}{2}{1002} & \gi{04}{2}{1003}
	\end{tabular}
	\caption{\textbf{Text and image seeds in DRAFT.} Each block fixes one prompt from \cref{fig:interpall} (library, hummingbird, robot, fox in reading order). Rows vary text seeds (42, 4242, 123456) and columns vary image seeds (1001--1003).}
	\label{fig:grid3}
\end{figure}

\section{RQ3: Continuation gain, text steps, and inference time}
\label{app:rq3}

\subsection{Trajectories after the shared checkpoint}
\label{app:traj}

\begin{figure}[H]
	\centering
	\includegraphics[width=0.72\textwidth]{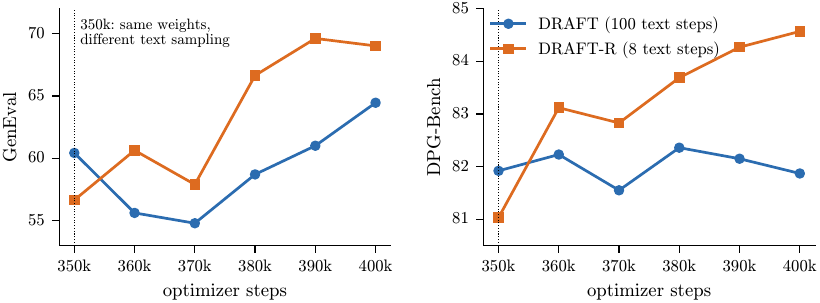}
	\caption{\textbf{Continuation from 350k.} Both curves start from the same weights. DRAFT uses 100 text steps and \DR uses eight. Both use 100 image steps (\cref{tab:h1}).}
	\label{fig:traj}
\end{figure}

The eight-step advantage in \DR emerges during the final 50k updates. At the shared 350k checkpoint, eight text steps trail 100 by 3.78 GenEval points. By 400k, the eight-step score has risen by 12.37 points for \DR and 2.36 for DRAFT. Eight steps now outperform 100 by 3.60 points for \DR, while DRAFT still scores 5.44 points higher at 100 steps (\cref{tab:steps}).

\begin{table}[H]
	\caption{\textbf{Default configurations and category results at six checkpoints.} The two 350k rows share the same weights. DRAFT rows use 100 text steps.}
	\label{tab:h1}
	\centering
	\footnotesize
	\setlength{\tabcolsep}{3.1pt}
	\begin{tabular*}{\linewidth}{@{\extracolsep{\fill}}c l c c c c c c c c@{}}
			\toprule
			Steps & Model & GenEval & Position & Colors & Color attr. & Counting & Two obj. & Single obj. & DPG-Bench \\
			\midrule
			350k & shared checkpoint, 100 text steps & 60.43 & 20.50 & 82.98 & 48.75 & 44.69 & 73.48 & 92.19 & 81.92 \\
			350k & shared checkpoint, 8 text steps & 56.65 & 19.50 & 79.79 & 37.00 & 44.38 & 67.68 & 91.56 & 81.03 \\
			\midrule
			360k & DRAFT (ours) & 55.62 & 22.00 & 78.99 & 37.00 & 40.00 & 67.93 & 87.81 & 82.23 \\
			360k & DRAFT-R (ours), 8 text steps & 60.64 & 19.00 & 84.84 & 43.75 & 50.00 & 70.96 & 95.31 & 83.12 \\
			\midrule
			370k & DRAFT (ours) & 54.79 & 21.25 & 73.40 & 19.50 & 46.25 & 73.99 & 94.38 & 81.55 \\
			370k & DRAFT-R (ours), 8 text steps & 57.90 & 20.00 & 83.51 & 40.75 & 41.88 & 66.92 & 94.38 & 82.83 \\
			\midrule
			380k & DRAFT (ours) & 58.71 & 22.25 & 80.05 & 44.75 & 44.69 & 67.42 & 93.12 & 82.36 \\
			380k & DRAFT-R (ours), 8 text steps & 66.65 & 27.50 & 88.30 & 55.25 & 52.81 & 78.54 & 97.50 & 83.69 \\
			\midrule
			390k & DRAFT (ours) & 61.01 & 22.50 & 82.71 & 49.50 & 49.06 & 69.44 & 92.81 & 82.15 \\
			390k & DRAFT-R (ours), 8 text steps & 69.62 & 33.00 & 85.90 & 62.00 & 59.06 & 80.56 & 97.19 & 84.27 \\
			\midrule
			400k & DRAFT (ours) & 64.46 & 28.25 & 85.37 & 49.00 & 53.44 & 74.75 & 95.94 & 81.87 \\
			400k & DRAFT-R (ours), 8 text steps & 69.02 & 30.50 & 88.03 & 57.75 & 58.13 & 82.83 & 96.88 & 84.57 \\
			\bottomrule
		\end{tabular*}
\end{table}

\clearpage
\subsection{Images and text at matched text steps}
\label{app:matched}

We vary text steps at 400k with fixed image settings (\cref{fig:steps}).

\begin{table}[H]
	\caption{\textbf{Text sampling steps and the metrics at both ends} (exact values of \cref{fig:steps}). BLEU and ROUGE-L use the 512 validation prompts, the full-retention rate uses 329 of them, and GenEval uses 553 prompts with 4 images each. $\Delta$ is the paired GenEval difference, \DR minus DRAFT, computed from unrounded scores. The continuation of \DR generates $D$ with 8 steps.}
	\label{tab:steps}
	\centering
	\footnotesize
	\setlength{\tabcolsep}{3pt}
	\begin{tabular*}{\linewidth}{@{\extracolsep{\fill}}c c c c c c c c c c@{}}
		\toprule
		 & \multicolumn{4}{c}{DRAFT} & \multicolumn{4}{c}{\DR} & \\
		\cmidrule(lr){2-5}\cmidrule(lr){6-9}
		Text steps & BLEU \up & ROUGE-L \up & Full retention \up & GenEval & BLEU \up & ROUGE-L \up & Full retention \up & GenEval & GenEval $\Delta$ \\
		\midrule
		1 & 0.73 & 7.42 & 20.4\% & 30.14 & 0.68 & 7.35 & 19.5\% & 54.68 & +24.54 \\
		2 & 3.72 & 19.12 & 43.2\% & 57.74 & 4.28 & 19.29 & 51.7\% & 69.40 & +11.65 \\
		4 & 6.97 & 23.94 & 57.8\% & 59.59 & 7.32 & 23.88 & 57.8\% & 70.22 & +10.63 \\
		8 & 7.96 & 24.61 & 66.6\% & 59.01 & 8.42 & 24.69 & 66.9\% & 69.02 & +10.00 \\
		16 & 8.73 & 25.09 & 71.7\% & 60.69 & 9.15 & 25.14 & 73.9\% & 68.03 & +7.34 \\
		32 & 9.57 & 25.68 & 77.5\% & 60.80 & 9.64 & 25.52 & 75.7\% & 65.47 & +4.66 \\
		64 & 10.33 & 26.31 & 77.8\% & 62.82 & 10.29 & 26.15 & 76.6\% & 63.86 & +1.04 \\
		100 & 10.41 & 26.35 & 80.5\% & 64.46 & 10.50 & 26.44 & 78.1\% & 65.42 & +0.96 \\
		\bottomrule
	\end{tabular*}
\end{table}

At eight steps, \DR gains 10.00 GenEval points with only a 0.30 percentage point change in full retention. Count-word retention falls by 7.92 points (\cref{tab:i5}). The read-out alone cannot distinguish changes in continuous $D$ from changes in the image branch.
For \DR, full retention rises from 57.8\% to 78.1\% between four and 100 steps, yet GenEval falls by 4.80 points. Higher lexical retention therefore does not guarantee better image synthesis.

\begin{table}[H]
	\caption{\textbf{Paired differences in lexical retention} (\DR minus DRAFT, percentage points) on 512 prompts with generation seed 42. Full retention uses the 329 prompts with checked terms. \emph{Default each} compares 8-step \DR with 100-step DRAFT. \emph{Both at 8 steps} matches the sampling budget.}
	\label{tab:i5}
	\centering
	\small
	\setlength{\tabcolsep}{4pt}
	\begin{tabular*}{\linewidth}{@{\extracolsep{\fill}\hskip 24pt}l c c@{\hskip 24pt}}
		\toprule
		Metric & Default each (8 / 100 steps) & Both at 8 steps \\
		\midrule
		color-word retention & $-$5.69 & +1.78 \\
		count-word retention & $-$14.85 & $-$7.92 \\
		position-word retention & $-$10.22 & +3.65 \\
		full retention (checked terms) & $-$13.68 & +0.30 \\
		\bottomrule
	\end{tabular*}
\end{table}

\subsection{Why 8 text steps}
\label{app:whysteps}

We use eight text steps at inference to match Route~5 training. On all 553 GenEval prompts, \DR scores highest at four steps (70.22). Its advantage over eight steps is 1.20 points.

\paragraph{Scope of the attribution.}
\label{app:p3}
During the last 50k steps, \DR introduces eight-step rollouts, raises the share of all updates using $P{+}D$ from 21.7\% to 45\% and adds 41\% training time (\cref{tab:cost}). \Cref{tab:exposure} averages over all 400k steps. The branch comparison measures the combined effect. Isolating rollout length would require varying it during training.
\clearpage

\subsection{Dual-view consistency and slot control in 8-step \DR}
\label{app:draftr_rq2}

\begin{table}[H]
	\caption{\textbf{Dual-interface consistency and empty-$D$ ablation on 8-step \DR} (GenEval, 553 prompts $\times$ 4 images = 2,212 prompt- and seed-matched samples).}
	\label{tab:draftr_rq2}
	\centering
	\small
	\setlength{\tabcolsep}{4pt}
	\begin{tabular*}{\linewidth}{@{\extracolsep{\fill}}l c c c c c c c c@{}}
		\toprule
		Condition (8-step \DR) & Overall \up & Single Obj & Two Obj & Counting & Colors & Position & Color Attr & $\Delta$ vs.\ $P{+}D$ \\
		\midrule
		Continuous $D$ ($P{+}D$, default) & 70.34 & 97.81 & 82.83 & 58.13 & 88.30 & 32.75 & 62.25 & Baseline \\
		Text interface ($P{+}E(d)$) & 71.01 & 97.81 & 83.59 & 60.31 & 89.36 & 32.25 & 62.75 & +0.67 \\
		Empty $D$ slot (\texttt{no\_d}) & 65.77 & 94.38 & 72.98 & 62.81 & 82.18 & 28.50 & 53.75 & $-$4.58 \\
		\bottomrule
	\end{tabular*}
\end{table}

With matched image seeds across conditions (\cref{tab:draftr_rq2,tab:extexp}), the continuous baseline scores 70.34. The standalone multi-worker run in \cref{tab:main} gives 69.02. Both interfaces pass on 1,430 images and fail on 550, for 89.5\% agreement. Only continuous $D$ passes on 109 and only re-encoded text on 123 (McNemar $p=0.393$).

\paragraph{Read-out audit and external-description lexical checks.}
The audit in \cref{app:audit} flags 135 of 2,212 \DR read-outs. Failure rates are 53.3\% for flagged images and 28.9\% for the remaining 2,077. The check catches 10.7\% of failures.
For \cref{tab:extexp}, we check color, count and position terms in one expansion per GenEval prompt ($n=553$). Single-pass retention is 96.6\% for Qwen3.5-0.8B, 96.9\% for Qwen2.5-1.5B-Instruct and 100\% for Qwen3-1.7B. The 27B teacher reaches 100\% with up to four rounds of checks.

\paragraph{Control through the description.}
When $P$ leaves a detail open, CLIP favors the attribute specified in $D$ in 98 of 100 pairs for \DR and all 100 for DRAFT. In the 60 edits from \cref{sec:edit}, direct prompt edits succeed more often than read-out edits for both models (\DR 95.0\% vs.\ 61.7\%, DRAFT 93.3\% vs.\ 88.3\%). When both edits succeed, read-out edits better preserve the original image. Whole-image CLIP similarity is higher for read-out edits than for direct edits (0.953 vs.\ 0.847 for \DR on 36 pairs and 0.907 vs.\ 0.839 for DRAFT on 52 pairs).

\subsection{Inference time}
\label{app:timing}

Timings in \cref{tab:extexp,tab:q1} use one A800 (80\,GB), batch size one and the first 15 GenEval prompts after three warm-ups. Both DRAFT models use BF16 autocast with compilation off and GPU synchronization at each stage boundary. MiniT2I-L/16 uses its official implementation.
Prompt encoding (about 0.02\,s) contributes to the continuous end-to-end time and the text-stage share. The text-flow sampling column reports sampling alone. The 0.56\,s in \cref{tab:extexp} combines sampling (0.528\,s) and decoding (0.033\,s). Re-encoding adds 0.022\,s.

\begin{table}[H]
	\caption{\textbf{Stage timings at batch size 1} (seconds per image, mean $\pm$ sample standard deviation over 15 GenEval prompts after 3 warm-up runs on an uncontended single NVIDIA A800 80GB GPU).}
	\label{tab:q1}
	\centering
	\small
	\setlength{\tabcolsep}{2.5pt}
	\begin{tabular*}{\linewidth}{@{\extracolsep{\fill}}l c c c c c c c@{}}
		\toprule
		Model & \shortstack{Text\\steps} & \shortstack{Text-flow\\sampling} & \shortstack{Image flow,\\100 steps} & \shortstack{Parallel\\decoding} & \shortstack{Re-\\encoding} & \shortstack{End-to-end,\\continuous} & \shortstack{Text-stage\\share} \\
		\midrule
		DRAFT (ours) & 100 & 6.578 $\pm$ 0.022 & 12.266 $\pm$ 0.042 & 0.034 $\pm$ 0.000 & 0.023 $\pm$ 0.001 & 18.866 $\pm$ 0.047 & 34.98\% \\
		\DR (ours) & 8 & 0.528 $\pm$ 0.010 & 12.270 $\pm$ 0.171 & 0.033 $\pm$ 0.001 & 0.022 $\pm$ 0.001 & 12.819 $\pm$ 0.179 & 4.29\% \\
		\DR (ours), 100 steps & 100 & 6.640 $\pm$ 0.023 & 12.349 $\pm$ 0.040 & 0.034 $\pm$ 0.000 & 0.023 $\pm$ 0.001 & 19.011 $\pm$ 0.042 & 35.04\% \\
		MiniT2I-L/16 (fp32, CFG 5) & --- & --- & 9.353 $\pm$ 0.012 & --- & --- & 9.374 $\pm$ 0.012 & --- \\
		MiniT2I-L/16 (bf16, CFG 6) & --- & --- & 8.361 $\pm$ 0.007 & --- & --- & 8.381 $\pm$ 0.007 & --- \\
		\bottomrule
	\end{tabular*}
\end{table}

Single-pass expanders use vLLM (BF16, eager execution, thinking disabled). Qwen3.5-0.8B, Qwen2.5-1.5B-Instruct and Qwen3-1.7B average 187.5, 132.3 and 158.9 output tokens, respectively. We omit latency for the multi-round teacher.
Relative to DRAFT, \DR cuts text sampling time by a factor of 12.46, but the image stage still takes 12.27\,s. End-to-end latency drops by 32\% and remains 37--53\% above the two MiniT2I-L/16 timings.

\clearpage
\section{Other sampling ablations}
\label{app:sampling}

\subsection{Image sampling steps}

Halving image steps from 100 to 50 changes GenEval by $+0.03$ points for \DR and $-2.16$ for DRAFT. At 10 steps both lose at least 4.89 points (\cref{tab:o2}).

\begin{table}[H]
	\caption{\textbf{Changing the number of image steps} while keeping the text steps and CFG (DRAFT: 100 text steps; \DR: 8 text steps; text CFG 2; image CFG 6). Entries are the official GenEval score on 2,212 images and the paired difference to the default 100 steps.}
	\label{tab:o2}
	\centering
	\small
	\setlength{\tabcolsep}{4pt}
	\begin{tabular*}{\linewidth}{@{\extracolsep{\fill}}l c c c c@{}}
			\toprule
			 & \multicolumn{2}{c}{\DR} & \multicolumn{2}{c}{DRAFT} \\
		\cmidrule(lr){2-3}\cmidrule(lr){4-5}
		Image steps & GenEval & vs.\ 100 steps & GenEval & vs.\ 100 steps \\
			\midrule
			10 & 64.13 & $-$4.89 & 56.79 & $-$7.67 \\
			25 & 67.79 & $-$1.23 & 60.66 & $-$3.79 \\
			50 & 69.05 & +0.03 & 62.30 & $-$2.16 \\
			100 (default) & 69.02 & --- & 64.46 & --- \\
			200 & 69.50 & +0.48 & 63.40 & $-$1.06 \\
			\bottomrule
		\end{tabular*}
\end{table}

\subsection{Image and text CFG}

\begin{table}[H]
	\caption{\textbf{Changing one CFG scale at a time on GenEval.} All runs use 100 image steps, and the other CFG scale stays at its default.}
	\label{tab:o3}
	\centering
	\small
	\setlength{\tabcolsep}{4pt}
	\begin{tabular*}{\linewidth}{@{\extracolsep{\fill}}l c c c c c@{}}
			\toprule
			 & & \multicolumn{2}{c}{\DR} & \multicolumn{2}{c}{DRAFT} \\
		\cmidrule(lr){3-4}\cmidrule(lr){5-6}
		Setting & Value & GenEval & vs.\ default & GenEval & vs.\ default \\
			\midrule
			image CFG & 4 & 67.35 & $-$1.67 & 62.41 & $-$2.04 \\
			image CFG & 6 (default) & 69.02 & --- & 64.46 & --- \\
			image CFG & 8 & 70.05 & +1.03 & 63.50 & $-$0.96 \\
			\midrule
			text CFG & 1 & 68.35 & $-$0.67 & 55.45 & $-$9.01 \\
			text CFG & 2 (default) & 69.02 & --- & 64.46 & --- \\
			text CFG & 3 & 70.65 & +1.63 & 65.22 & +0.77 \\
			text CFG & 6 & 70.73 & +1.71 & --- (not evaluated) & --- \\
			\bottomrule
		\end{tabular*}
\end{table}

For \DR, raising text CFG from 2 to 3 adds 1.63 GenEval points. Raising it further to 6 adds only 0.09. Image CFG 8 versus 6 gives $+1.03$ points for \DR and $-0.96$ for DRAFT (\cref{tab:o3}).

\end{document}